\documentclass{article} %
\usepackage{iclr2027_conference,times}

\usepackage{amsmath,amsfonts,bm}

\def\eqref#1{equation~\ref{#1}}

\def\1{\bm{1}}

\DeclareMathAlphabet{\mathsfit}{\encodingdefault}{\sfdefault}{m}{sl}
\SetMathAlphabet{\mathsfit}{bold}{\encodingdefault}{\sfdefault}{bx}{n}

\usepackage{xargs}     
\usepackage{float}
\usepackage{makecell}
\usepackage{multirow, booktabs}
\usepackage{siunitx}
\usepackage{multirow}
\usepackage{tabularx}
\usepackage{blindtext}%
\usepackage{graphicx}
\usepackage{hyperref}
\usepackage{url}
\usepackage{amsthm}
\usepackage{thmtools,thm-restate}
\makeatletter
\@ifundefined{newcounteralias}{}{%
  \let\vpd@orig@newcounteralias\newcounteralias
  \renewcommand*\newcounteralias[2]{%
    \def\vpd@ctr@a{#1}\def\vpd@ctr@b{#2}%
    \ifx\vpd@ctr@a\vpd@ctr@b\else\vpd@orig@newcounteralias{#1}{#2}\fi}}
\makeatother
\usepackage{wrapfig}
\usepackage[capitalize,noabbrev]{cleveref}
\usepackage{capt-of}
\usepackage{xcolor}

\declaretheorem[name=Theorem, numberwithin=section]{theorem}

\declaretheorem[name=Proposition, sibling=theorem]{proposition}
\declaretheorem[name=Corollary,   sibling=theorem]{corollary}
\declaretheorem[name=Lemma,       sibling=theorem]{lemma}
\declaretheorem[name=Definition, sibling=theorem, style=definition]{definition}

\title{Variance Path Diffusion: Per-Region Noise Schedules for Inpainting and Motion In-Betweening}

\author{%
\hspace*{-\tabcolsep}%
\makebox[\textwidth][c]{%
\begin{tabular}[t]{c}
Seong Jong Yoo$^1$ \hspace{2.5em} Vaishnavi S Patil$^1$ \hspace{2.5em} Joseph JaJa$^2$ \\[2pt]
Yiannis Aloimonos$^1$ \hspace{2.5em} Cornelia Ferm\"{u}ller$^1$ \\[6pt]
\mdseries $^1$Department of Computer Science \hspace{2.5em} $^2$Electrical and Computer Engineering \\
\mdseries University of Maryland, College Park, MD 20742, USA \\
\mdseries \texttt{\{yoosj, vspatil, josephj, jyaloimo, fermulcm\}@umd.edu}
\end{tabular}}%
\hspace*{-\tabcolsep}%
}

\iclrfinalcopy %
\begin{document}

\maketitle
\lhead{Preprint}   
\begin{abstract}
Diffusion models corrupt each coordinate on a single, predefined noise schedule, yet most conditional tasks, such as inpainting, local editing, and motion in-betweening, require noise levels that differ across space and time.
{Existing methods specify such region-wise schedules separately for each task.}
{We study the problem by treating the variance as a random variable.}
Variance Path Diffusion (VPD) models the cumulative noise as a Gamma process pinned in expectation to a nominal schedule, making variance allocation a free design variable. 
{We show that under a shared rate, a well-behaved low-noise regime forces the path to be nearly deterministic,}
and repair it with a Time-Varying-Rate (TVR) construction based on Beta thinning, which restores admissible VPD properties while leaving the marginals intact, and show that the randomness of the path is bounded and empirically does not affect quality. What remains is structure.
A single allocation parameter $\gamma$, applied at sampling time to one model trained once, spans unconditional generation, editing, and inpainting. VPD covers temporal allocation for motion. 
VPD achieves the lowest or tied all-joint keyframe error on HumanML3D in-betweening, and sets a new state of the art for inpainting on FFHQ, LSUN Bedroom, and ImageNet.\footnote{https://seongjong-yoo.github.io/vpd/}

\end{abstract}
\addtocontents{toc}{\protect\setcounter{tocdepth}{0}}
\section{Introduction}
\label{sec:intro}
Diffusion models corrupt every coordinate according to a single  predefined schedule~\cite{ddpm, songScoreBasedGenerativeModeling2021, edm}. While this symmetry across coordinates is appropriate for unconditional generation, it is unnatural for most conditional tasks. In image inpainting, one region must be synthesized from pure noise while another must be preserved; in local editing, two regions should be assigned different noise levels; in motion in-betweening, keyframes must be preserved while the trajectory between them is generated. These tasks share one requirement: the noise levels vary across regions of the data. 

A growing body of empirical work addresses this exact requirement by assigning different noise levels to different regions such as region-aware diffusion~\cite{RAD}, per-pixel time indices ~\cite{mayetTDPaintFasterDiffusion2025}, patch-wise generation~\cite{papaAsyncPatchDiffusionSpatiallyflexible2026}, and per-token noise levels along the sequence axis~\cite{chenDiffusionForcingNexttoken2024}. 
{Each of these methods assigns a separate noise level to each region or token. What is still missing is a \textbf{unified formulation} that covers the continuum from unconditional generation through local editing to inpainting, with a single control that moves one model along it.}

This paper aims to supply {such a formulation, and arrives at it by treating} the variance itself as a random variable. 
We model the variance as a stochastic process, specifically a Gamma process, whose mean is pinned to the nominal schedule. 
We study the constraint this formulation imposes and refer to the resulting framework as Variance Path Diffusion (VPD). 
The construction of the Gamma process keeps the entire model closed-form, where the forward marginals are Gaussian conditioned on the realized variance, the reverse transition is a Brownian bridge, the ELBO decomposes exactly, and the variance posterior is a generalized inverse Gaussian distribution. 
Moreover, a Gamma-Dirichlet duality separates the path into a total budget and its allocation over time, and shows that the data constrain only the total, while the allocation is a design variable. 
{Section~\ref{sec:inpaint} applies the same separation across space. It normalizes the pixel-averaged noise level to the nominal schedule and specifies the allocation between regions with a single ratio.}

The naive construction, however, {is constrained}. Gamma process additivity requires a rate parameter ($b$) shared across time, while matching the nominal schedule ($\bar\sigma_{t}^{2}$) in expectation ties the shape parameter ($A_t$) to the schedule, $A_t = b\bar\sigma_t^2$. 
Taking the ratio of the two endpoints eliminates the rate and pins the dynamic range of the shape to $\sigma_{\min}^2/\sigma_{\max}^2$, a quantity that no choice of schedule profile, number of steps, or stochasticity scale can alter. 
We identify a sufficient condition, $A_1 > 1$, under which the construction is well behaved.
Freeing the rate parameter removes {the constraint} while preserving every closed-form property ($\S$~\ref{sec:TVR}).

\begin{figure}[t]
	\centering
	\includegraphics[width=\linewidth]{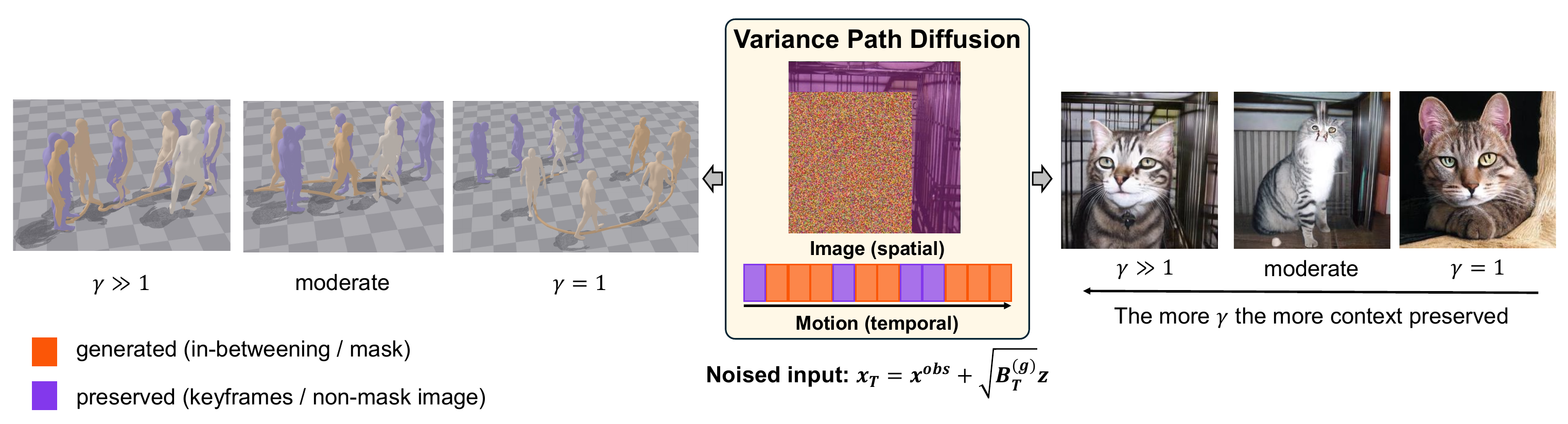}
	\caption{\textbf{Overview.} 
    Variance Path Diffusion assigns each region its own noise level through a single ratio $\gamma$ (center: masked regions start fully noised, the rest near the observation).
    The same model and the same $\gamma$ serve both axes: across time in motion in-betweening (left), and across space in image (right).
    Larger $\gamma$ preserves more of the observation, $\gamma=1$ is unconditional generation.
	}
	\label{fig:teaser}
\end{figure}

Region-wise variance allocation follows naturally in this framework (Fig.~\ref{fig:teaser}). Scaling the variance of each region by a deterministic multiplier, {normalized so that the pixel-weighted average stays} on the nominal schedule, yields a one-parameter dial $\gamma$ that moves the model continuously across unconditional generation ($\gamma = 1$), local editing (moderate $\gamma$), and inpainting ($\gamma \gg 1$). 
Critically, VPD is not constrained to the spatial axis.
The same framework in image inpainting transfers to the temporal axis in motion in-betweening, where keyframes play the role of the preserved region. 
Empirically, VPD achieves state-of-the-art performance on FFHQ, LSUN Bedroom, and ImageNet inpainting and keyframe error metrics on HumanML3D motion in-betweening. 
Furthermore, VPD provides the dial $\gamma$ which controls how much of the unmasked region to preserve, showing gradual transitions from inpainting to pure generation.
We therefore argue that VPD addresses a broad family of variance-allocation problems.

Our contributions are: 
(1) \textbf{A framework.} We construct Variance Path Diffusion, a diffusion model whose variance path is a Gamma process pinned in expectation to a nominal schedule with every quantity in closed-form formulation ($\S$~\ref{sec:main_vpd}). We further generalize VPD via a multiplicative Beta-thinning construction with every quantity in closed form, while alleviating problems caused by the shared-rate construction of the Gamma process ($\S$~\ref{sec:TVR}).
(2) \textbf{A negative result.} 
Under a shared rate, the condition that guarantees well-behaved training and the stochasticity that motivated the construction {trade off against each other}
($\S$~\ref{sec:VPD_fails}).
(3) \textbf{Allocation across domains.} We instantiate per-region variance allocation with a single control parameter $\gamma$ and show that identical mechanisms cover spatial allocation in image domain, and temporal allocation in the motion domain ($\S$~\ref{sec:inpaint}). 
\section{Variance Path Diffusion}
\label{sec:main_vpd}
Throughout this section, we treat the variance as a single scalar process shared by all coordinates. The extension to per-region variance, which is what makes inpainting and motion in-betweening possible, is introduced in $\S$~\ref{sec:inpaint}.

\subsection{Notation and setup}
\label{sec:notation}
Let $x_{0}\in \mathbb{R}^{d}$ denote the data and let $t=1,\cdots, T$ index discrete diffusion steps. We adopt the variance-exploding (VE) parameterization throughout\footnote{A variance-preserving parameterization follows
by reparameterizing the VE path, see Appendix~\ref{app:vp}.}, in which the forward process adds noise without rescaling the signal:

\begin{equation}
x_{t}=x_{t-1}+ \sqrt{\beta_{t}}\epsilon_{t}, \quad \epsilon_{t}\sim\mathcal{N}(0,I),    
\label{eq:VE_forward}
\end{equation}

such that $x_{t}=x_{0}+\sqrt{B_{t}}\epsilon$ with $B_{t}=\sum\limits_{s\leq t}\beta_{s}$ the cumulative variance at step $t$. The terminal distribution is $p(x_{T})=\mathcal{N}(0, \sigma_{\star}^{2}I)$ with $\sigma_{\star}^{2} \gg \mathrm{Var}[x_{0}]$. In standard diffusion, $\{\beta_{t}\}$ is a fixed schedule. VPD instead treats it as a random variable. 

\subsection{The VPD construction}
\label{sec:vpd_construction}
\begin{definition}[\textbf{VPD forward process}]
Let the variance increments be independent Gamma variables
$\beta_{t}\sim \mathrm{Ga}(a_{t}, b)$, where $a_t$ is the shape at step $t$ and $b>0$ is the rate, shared across all steps. By the additivity of the Gamma distribution with a shared rate parameter, the cumulative variance is again a Gamma distribution. Specifically,
$
B_{t}:= \sum\limits_{s\leq t}\beta_{s}\sim \mathrm{Ga}(A_{t},b ), A_{t}:=\sum\limits_{s\leq t}a_{s},
$
and the forward process conditioned on the data and the realized variance is the Gaussian, 
$q(x_{t}|x_{0},B_{t})=\mathcal{N}(x_{t};x_{0},B_{t}I).$
\end{definition}
The variance is positive almost surely, since Gamma is supported on $\mathbb{R}_{>0}$. Furthermore, the path $B_{1}\leq \cdots\leq B_{T}$ is monotone almost surely, since the increments are positive. Monotonicity can be viewed as monotone decay of the $\mathrm{SNR}$ (Appendix~\ref{app:vp_state_map}). 

\paragraph{Coupling to a noise schedule.} 
The shapes $\{a_{t}\}$ are determined by requiring the resulting process to match a target noise schedule $\bar{\sigma}_{t}^{2}$ in expectation, $\mathbb{E}[B_{t}]= \frac{A_{t}}{b}=\bar \sigma_{t}^{2}$ which yields $ A_{t}=b\bar \sigma_{t}^{2}.$
It is convenient to separate the scale of the shapes from their profile. Let
$\phi_{t}:=\bar\sigma_t^2/\bar\sigma_T^2\in(0,1]$ denote the shape profile and $\kappa:=A_{T}$ its scale, such that $A_{t}=\kappa\phi_{t}$ and $b=\kappa/\bar\sigma_{T}^{2}$.
Since $B_{t}\sim\mathrm{Ga}(A_{t},b)$, which implies $\mathbb{E}[B_{t}]=A_{t}/b$ and
$\mathrm{Var}[B_{t}]=A_{t}/b^{2}$, the relative standard deviation (RSD) is
$\mathrm{RSD}[B_{t}]=A_{t}^{-1/2}=(\kappa\phi_{t})^{-1/2}$, so the shape alone
governs how far the realized variance deviates from its mean while the mean stays pinned to the schedule for every $\kappa$ and as $\kappa\to\infty$ the path concentrates and VPD recovers the deterministic VE sampler.
The shared rate, however, leaves no freedom in $\phi$. Then $A_{t}=b\bar\sigma_{t}^{2}$ forces $\phi_{t}=\bar\sigma_{t}^{2}/\bar\sigma_{T}^{2}$ where the shape profile
\emph{is} the schedule profile, and $\kappa$ is the only remaining degree of freedom. This identity is the source of the degeneracy analyzed in \S\ref{sec:VPD_fails}, and freeing $\phi$ from the schedule is precisely what \S\ref{sec:TVR} accomplishes.

\subsection{Reverse transitions}
\label{sec:vpd_reverse}
Given the variance path, the reverse transition is a Gaussian conjugate update. Using $q(x_{t-1}|x_{0},B_{t-1})=\mathcal{N}(x_{0},B_{t-1}I)$ and $q(x_{t}|x_{t-1},\beta_{t})=\mathcal{N}(x_{t-1},\beta_{t}I)$, we obtain $q(x_{t-1}|x_{t},x_{0},B_{t}) = \mathcal{N}\left(\frac{\beta_t\, x_0 + B_{t-1}\, x_t}{B_{t}},\frac{B_{t-1}\beta_t}{B_t} I \right)$.
Introducing the \textit{normalized fraction}, $w:=\frac{\beta_{t}}{B_{t}}\sim \mathrm{Beta}(a_{t},A_{t-1})$ (Gamma-Beta relation Appendix~\ref{app:gamma_beta}), the transition becomes

\begin{equation}
    x_{t-1}=(1-w)x_{t}+wx_{0}+\sqrt{w(1-w)B_t }z,\quad z\sim\mathcal{N}(0,I).
\label{eq:reverse_kernel}
\end{equation}

The mean is an affine interpolation between the current state and the data, and with $w$ the interpolation weight, the injected noise has variance $w(1-w)B_{t}$.
The variance $w(1-w)B_{t}$ is non-negative only when $B_{t-1}\leq B_{t}$, and the transition would be undefined otherwise. We return to this condition in $\S$~\ref{sec:TVR}, where the rate is allowed to vary and monotonicity must be imposed explicitly. 

\paragraph{Committed paths}
Conditioning on the variance path therefore makes the entire reverse chain Gaussian, so the path can be drawn once before sampling (Appendix~\ref{app:committed_path})

\begin{figure}[t]
	\centering
	\includegraphics[width=\linewidth]{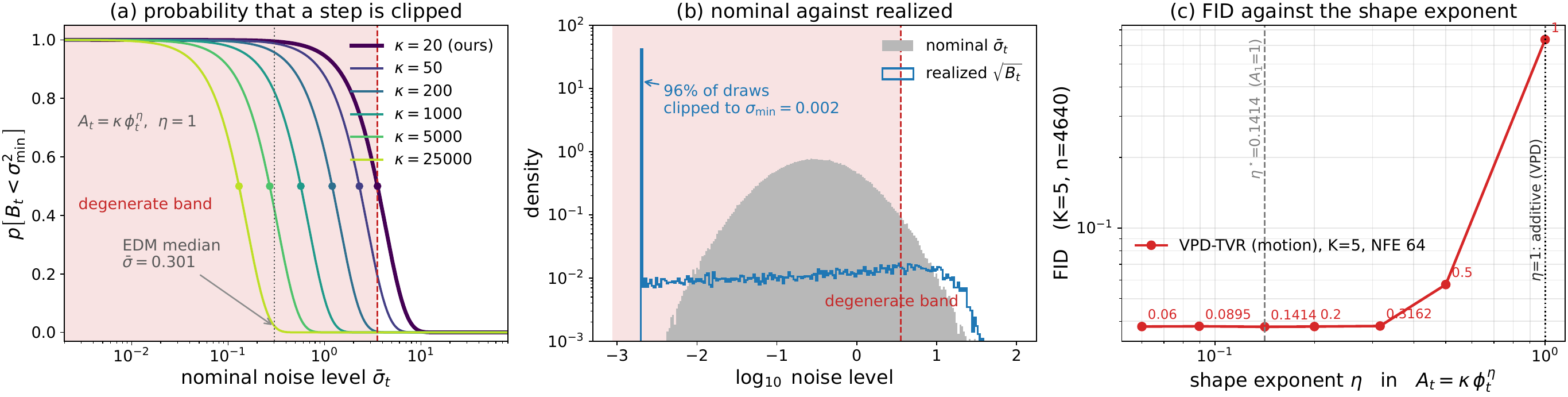}
	\caption{$\sigma\in[0.002,80]$, $A_t=\kappa\,\phi_t^{\eta}$.
    \textbf{(a)} Clipping probability against nominal level, $\eta=1$; pink marks where the median draw is clipped at $\kappa=20$.
    \textbf{(b)} Nominal against realized training levels, $\eta=1,\kappa=20$: 96\% collapse onto $\sigma_{\min}$.
    \textbf{(c)} Motion in-betweening FID against $\eta$, where $\eta=1$ is the shared-rate construction.
	}
	\label{fig:degeneracy}
\end{figure}

\section{{The Trade-off under a Shared Rate}}
\label{sec:VPD_fails}
The construction of $\S$~\ref{sec:main_vpd} is exact and its objective is in closed form, yet training on the sampled values collapses. This section shows that the collapse is a structural consequence of the shared rate that Gamma additivity requires.
Proposition~\ref{prop:end_bound} pins $A_1/A_T$ to the endpoint ratio, and 
{Corollary~\ref{cor:antinomy} gives the cost of the sufficient condition: if $A_1 > 1$, the terminal variance is nearly deterministic ($\mathrm{RSD}[B_T] < \sigma_{\mathrm{min}} / \sigma_{\mathrm{max}}).$}

\subsection{The endpoint bound}
Matching the noise schedule in expectation fixes the shapes at $A_{t}=b\bar\sigma_{t}^{2}$ ($\S$~\ref{sec:main_vpd}) and the ratio of the two endpoints eliminates the rate parameter. 

\begin{restatable}[Endpoint bound]{proposition}{EndPointBound}
\label{prop:end_bound}
For the shared rate construction of $\S$~\ref{sec:main_vpd}, and for any noise schedule $\bar\sigma_{1:T}$ with any number of steps $T$, and any stochasticity scale $\kappa$,
$\frac{A_{1}}{A_{T}}=\phi_{1}=\frac{\sigma_{\text{min}}^{2}}{\sigma_{\text{max}}^{2}}.$

\end{restatable}

The dynamic range of the shape parameter is therefore fixed by the two endpoints alone. Increasing $\kappa$ scales $A_{1}$ and $A_{T}$ together and leaves the ratio unchanged and changing the shape of the schedule moves only the intermediate values whereas changing $T$ moves nothing at all. 
The following Corollary tells what it would take to keep $A_1 > 1$. 

\begin{restatable}[\textbf{{Trade-off under the shared rate}}]{corollary}{antinomy}
\label{cor:antinomy}
If $A_{1}>1$ then $b > \sigma_{\text{min}}^{-2}$ and hence 
$\kappa = A_{T}=b\sigma_{\text{max}}^{2}> \frac{1}{\phi_{1}}, \quad \mathrm{RSD}[B_T] = \kappa^{-1/2} \;<\; \sqrt{\phi_1} = \frac{\sigma_{\min}}{\sigma_{\max}}.$

\end{restatable}

For the same range this requires $\kappa > 1.6 \times 10^{9}$ and forces $\mathrm{RSD}[B_{T}]< 2.5\times 10^{-5}$. Under a shared rate parameter one cannot have both a well behaved low noise regime and a path that is stochastic in any meaningful sense. The parameter $\kappa$ trades one against the other but cannot supply both. 

\subsection{The degeneracy}
\label{sec:band}
The realized variance is clipped at $\sigma_{\text{min}}^{2}$ for numerical reasons, and Proposition~\ref{prop:end_bound} makes clipping common in practice. Writing $z=b\sigma_{\text{min}}^{2}$, we can determine the clipping probability in closed form, 
$
    P(B_{t}< \sigma_{\min}^{2})= \frac{\gamma(A_{t},z)}{\Gamma(A_{t})}\approx \frac{z^{A_{t}}}{\Gamma(A_{t}+1)},
$
with $(z\ll 1)$ 
where $\gamma$ is the lower incomplete Gamma function, $\Gamma$ is Gamma function and $A_{t}=b\bar\sigma_{t}^{2}$. Since $A_{t}$ enters as an exponent, the probability tends to one whenever $A_{t}\to 0$, as shown in  Figure~\ref{fig:degeneracy}. Clipping is not confined to a neighborhood of $\sigma_{\text{min}}$ but covers the entire low noise half of the schedule, and marginalizing over the diffusion time as a training batch does, 96\% of draws collapse onto a single atom as shown in Fig.~\ref{fig:degeneracy}(b). What the denoiser sees is an atom, a nearly empty band extending to $\bar\sigma \approx 3.5$, and a surviving region above it. All these phenomena share a single cause, $A_t=b\bar\sigma_t^2$, where the shape is the schedule in different units with its range fixed.

\section{Generalized VPD: Time-Varying Rate}
\label{sec:TVR}
The trade-off of $\S$~\ref{sec:VPD_fails} stems from a single choice, fixing the rate. Freeing it breaks Gamma additivity, since a sum of Gamma increments with different rates is no longer Gamma. 
Therefore, we replace the sum by a product: Gamma is closed under multiplication by an independent Beta with matching parameters. The resulting construction contains $\S$~\ref{sec:main_vpd} as the special case $\eta=1$ ($\S$~\ref{sec:generalized_VPD}).

\subsection{The multiplicative construction}
\begin{definition}[\textbf{Beta thinning path}] 
\label{def:beta_thinning}
Let $\{A_{t}\}_{t=0}^{T}$ be strictly increasing and $\{b_{t}\}_{t=0}^T$ positive, and set $\zeta_{t}=b_{t}/b_{t-1}$. Draw 
$B_{T}\sim \mathrm{Ga}(A_{T},b_{T}), V_{t}\sim \mathrm{Beta}(A_{t-1},A_{t}-A_{t-1})$
with $\{B_{T}\}\cup \{V_{t}\}$ mutually independent, and define 
$B_{t-1}=\zeta_{t}V_{t}B_{t}.$
\end{definition}
We refer to this as the time varying rate (TVR) construction. Note that the first Beta parameter is the cumulative shape and the second is the increment, the reverse of the convention for $w$ in $\S$~\ref{sec:vpd_reverse}.

\begin{restatable}[\textbf{Exact marginals}]{proposition}{ExactMarginals}
\label{prop:exact_marginals}
Under Definition~\ref{def:beta_thinning}, $B_{t}\sim \mathrm{Ga}(A_{t},b_{t})$ for every $t$.
\end{restatable}

Setting $b_{t}=A_{t}/\bar\sigma_{t}^{2}$ therefore gives $\mathbb{E}[B_{t}]=\bar\sigma_{t}^{2}$ exactly, while the relative fluctuation $\mathrm{RSD}[B_{t}]=A_{t}^{-1/2}$ is now determined by $A_{t}$ alone and is decoupled from the schedule. The endpoint bound of Proposition~\ref{prop:end_bound} does not apply, because it was a statement about $A_{t}=b\bar\sigma_{t}^{2}$ under a constant $b$.

\begin{restatable}[\textbf{Monotonicity}]{proposition}{Monotonicity}
\label{prop:monoton_6}
$B_{t-1}\leq B_{t}$ almost surely iff $\zeta_{t}\leq 1$, equivalently 
$\frac{A_{t}}{A_{t-1}}\le \frac{\bar\sigma_{t}^{2}}{\bar\sigma_{t-1}^{2}}$.
\end{restatable}

The shape may grow with $t$, but no faster in relative terms than the variance itself. Monotonicity is required for the Brownian bridge representation of $\S$~\ref{sec:vpd_reverse} and for the reverse kernel. 

\subsection{Exact coarsening}
Composing $k$ steps of Definition~\ref{def:beta_thinning} gives the following proposition.

\begin{restatable}[\textbf{Exact coarsening}]{proposition}{ExactCoarsening}
\label{prop:exact_coarsening}
For any $k \geq 1$, 
$B_{t-k}=\left(\prod_{s=t-k+1}^{t}\zeta_{s}\right)\left(\prod_{s=t-k+1}^{t}V_{s}\right)B_{t}$ where 
$\prod_{s=t-k+1}^{t}\zeta_{s}=\frac{b_{t}}{b_{t-k}},\quad \prod_{s=t-k+1}^{t}V_{s}\sim\mathrm{Beta}(A_{t-k},A_{t}-A_{t-k}).$
\end{restatable}

This is the multiplicative counterpart of the role played by Gamma additivity in $\S$~\ref{sec:main_vpd} and unlike additivity it imposes no constraint on rate parameter. 

\subsection{Reverse kernel}
\label{sec:tvr_reverse}
Define the effective removed fraction $\tilde w_{t}=1-\zeta_{t}V_t$ so that $B_{t-1}=(1-\tilde w_{t})B_{t}$ as in $\S$~\ref{sec:vpd_reverse}. 
Writing $\mu=\mathbb{E}[V_{t}]=A_{t-1}/A_{t}$ and substituting $\zeta_{t}=(A_{t}\bar\sigma_{t-1}^{2})/(A_{t-1}\bar\sigma_{t}^{2})$, the shape ratios cancel between the two factors and $\mathbb{E}[\tilde w_{t}]=1-\zeta_{t}\mu=1- \frac{\bar\sigma_{t-1}^{2}}{\bar\sigma_{t}^{2}}$. The mean fraction of variance removed at each step is therefore the nominal schedule itself, independent of the shape profile. Equivalently, this is forced by $\mathbb{E}[B_{t}]=\bar\sigma_{t}^{2}$ together with $\tilde w_{t}\perp B_{t}$. The deterministic factor $\zeta_{t}$ carries the schedule while the Beta factor contributes only multiplicative jitter about it,  in contrast to $\S$~\ref{sec:main_vpd} where $\zeta_{t}=1$ and the Beta factor had to produce the entire reduction on its own.

\subsection{A generalized form of shared rate construction}
\label{sec:generalized_VPD}
A convenient parameterization takes the shape profile to be a power of the schedule 
$A_{t}=\kappa \phi_{t}^{\eta}$ where $\eta \in [0, 1]$ and $\kappa:=A_{T}$ 
with $\phi_{t}=\bar\sigma_{t}^{2}/\bar\sigma_{T}^{2}$ as in $\S$~\ref{sec:vpd_construction}. 
First, \textit{monotonicity is automatic.} Proposition~\ref{prop:monoton_6} requires $A_{t}/A_{t-1}\leq\bar\sigma_{t}^{2}/\bar\sigma_{t-1}^{2}$, and substituting gives $(\bar\sigma_{t}^{2}/\bar\sigma_{t-1}^{2})^{\eta}\leq\bar\sigma_{t}^{2}/\bar\sigma_{t-1}^{2}$, which holds for every $t$ whenever $\eta\leq 1$.
Second, \textit{the shared rate construction is the endpoint $\eta=1$.} There $A_{t}=\kappa \phi_{t}=b\bar\sigma_{t}^{2}$ with $b=\kappa/\bar\sigma_{T}^{2}$ constant, so $\zeta_{t}=1$, and $1-V_{t}$ has the law of $w$ from $\S$~\ref{sec:vpd_reverse}. Definition~\ref{def:beta_thinning} then reduces exactly to the construction of $\S$~\ref{sec:vpd_construction}, and Proposition~\ref{prop:end_bound} applies. The VPD training collapse is shown in Fig.~\ref{fig:degeneracy}(c).
Third, \textit{the dynamic range is under direct control.} Since $A_{1}/\kappa=\phi_{1}^{\eta}$, the ratio that Proposition~\ref{prop:end_bound} pinned to $\phi_{1}$ becomes $\phi_{1}^{\eta}$, and requiring $A_{1}>1$ gives the design inequality $\eta < \frac{\log\kappa}{L}$, where $L:=\log(1/\phi_{1})$.
{The analysis of $\S$ 2-4 concerns a scalar path. Section~\ref{sec:inpaint} builds a per-region construction on it, using the law for its structure and placing the spatial contrast in the rate.}
\section{Per-Region Variance and Inpainting}
\label{sec:inpaint}
Everything so far has treated the variance as a single scalar shared by all coordinates. 
Once the variance may differ across regions, with a per-pixel level as the limiting case, one formulation covers tasks usually handled separately: inpainting, local editing, and generation. 
Several recent methods parameterize a pixel-dependent noise level for this reason~\cite{RAD, mayetTDPaintFasterDiffusion2025, papaAsyncPatchDiffusionSpatiallyflexible2026}.
This section places that allocation in the framework of $\S$~\ref{sec:main_vpd}-\ref{sec:TVR}, fixing the total and specifying how it is split between regions.
There are two ways to allocate. One gives each region its own shape under a shared rate, which yields a spatial analogue of the duality of $\S$~\ref{sec:duality} but it encounters the difficulty of $\S$~\ref{sec:VPD_fails} while training (Appendix~\ref{app:shape_allocation}).
We take the other, which leaves the shape untouched. This section considers two regions and leaves general partitions to future work.

\label{sec:related_works}
\begin{table}[t]
    \centering
    \caption{Inpainting performance compared with SoTAs on the FFHQ, LSUN Bedroom, and ImageNet. All baseline values are from RAD~\cite{RAD}. We mark \textbf{Bold} for the best, and \underline{underline} for the second best performance.}
    \resizebox{\columnwidth}{!}{
    \begin{tabular}{lcccccccccccccccccccc}
    \Xhline{1pt}
         \multirow{3}{*}{Method} & \multicolumn{6}{c}{FFHQ}&&\multicolumn{6}{c}{LSUN Bedroom}&&\multicolumn{6}{c}{ImageNet} \\
         \cline{2-7}\cline{9-14} \cline{16-21}
         & \multicolumn{2}{c}{Box} & \multicolumn{2}{c}{Extreme}& \multicolumn{2}{c}{Wide} &&\multicolumn{2}{c}{Box} & \multicolumn{2}{c}{Extreme}& \multicolumn{2}{c}{Wide} &&\multicolumn{2}{c}{Box} & \multicolumn{2}{c}{Extreme}& \multicolumn{2}{c}{Wide}\\
         & FID$\downarrow$ & LPIPS$\downarrow$& FID$\downarrow$ & LPIPS$\downarrow$& FID$\downarrow$ & LPIPS$\downarrow$ && FID$\downarrow$ & LPIPS$\downarrow$& FID$\downarrow$ & LPIPS$\downarrow$& FID$\downarrow$ & LPIPS$\downarrow$&& FID$\downarrow$ & LPIPS$\downarrow$& FID$\downarrow$ & LPIPS$\downarrow$& FID$\downarrow$ & LPIPS$\downarrow$\\
         LaMa~\cite{LaMa} & 27.7 & 0.086 & 61.7 & 0.492 & 23.2 & 0.096 
         && - & - & - & - & - & - 
         && - & - & - & - & - & - \\
         
         Score-SDE~\cite{songScoreBasedGenerativeModeling2021} & 30.3 & 0.135 & 48.6 & 0.488 & 29.8 & 0.132 
         && 23.7 & 0.648 & 24.1 & 0.648 & 23.2 & 0.644 
         && 57.2 & 0.200 & 86.6 & 0.495 & 62.0 & 0.183 \\
         
         DDRM~\cite{DDRM}&  28.4 & 0.109& 48.1& 0.532& 27.5& 0.113
         && 20.5 & 0.166 & 33.1 & 0.450 & 26.4 & 0.190
         && 74.3 & 0.224 & 106.9 & 0.492 & 75.1 & 0.211 \\

         RePAINT~\cite{RePAINT} & 25.7 & 0.093 & 35.9 & 0.398 & 24.2 & 0.108
         && 20.5 & 0.176 & 23.5 & 0.461 & 21.4 & 0.161
         && 54.0 & 0.177 & 84.0 & 0.479 & 59.0 & 0.166 \\

         MCG~\cite{MCG} &  23.7 & 0.089 & \underline{30.6} & 0.366 &{22.1}& 0.099 
         && 19.9 & \underline{0.131} & {22.0} & \underline{0.395} & 20.9 & {0.108} 
         && 48.1 & \underline{0.132} & 58.4 & 0.448 & 56.9 & 0.124 \\

         DDNM~\cite{DDNM} & 30.4 & 0.089 & 87.7 & 0.353 & 30.4 & {0.089} 
         && 22.7 & 0.150 & 53.3 & 0.431 & 23.2 & 0.126 
         && 63.8 & 0.187 & 80.6 & 0.476 & 64.5 & 0.167 \\

         DeqIR~\cite{DeqIR} & 24.2 & 0.093 & 64.2 & 0.368 & 27.4 & 0.099 
         && 22.2 & 0.176 & 43.9 & 0.461 & 22.0 & 0.153
         && 66.5 & 0.195 & 99.5 & 0.505 & 68.4 & 0.182 \\

         RAD~\cite{RAD} & \underline{22.1} & \underline{0.074} & {33.4} & \underline{0.317} & \textbf{21.5} & \underline{0.078} 
         &&  \underline{19.2} & \underline{0.131} & \underline{21.6} & {0.399} & \underline{20.8} & \underline{0.107} 
         && \underline{47.0} & \textbf{0.118} & \underline{57.8} & \textbf{0.374} & \underline{56.7} & \underline{0.104} \\
         
         \hline
         VPD (ours) & \textbf{21.6} & \textbf{0.066} & \textbf{26.7} & \textbf{0.295} & \underline{21.7} & \textbf{0.073} 
         && \textbf{16.0} & \textbf{0.114} & \textbf{17.1} & \textbf{0.371} & \textbf{15.8} & \textbf{0.099} 
         && \textbf{41.4} & \textbf{0.118} & \textbf{51.4} & \underline{0.380} & \textbf{38.5} & \textbf{0.097} \\

    \Xhline{1pt}
    \end{tabular}
    }
    \label{tab:main_exp}
\end{table}
\begin{figure}[t]
	\centering
	\includegraphics[width=1\linewidth]{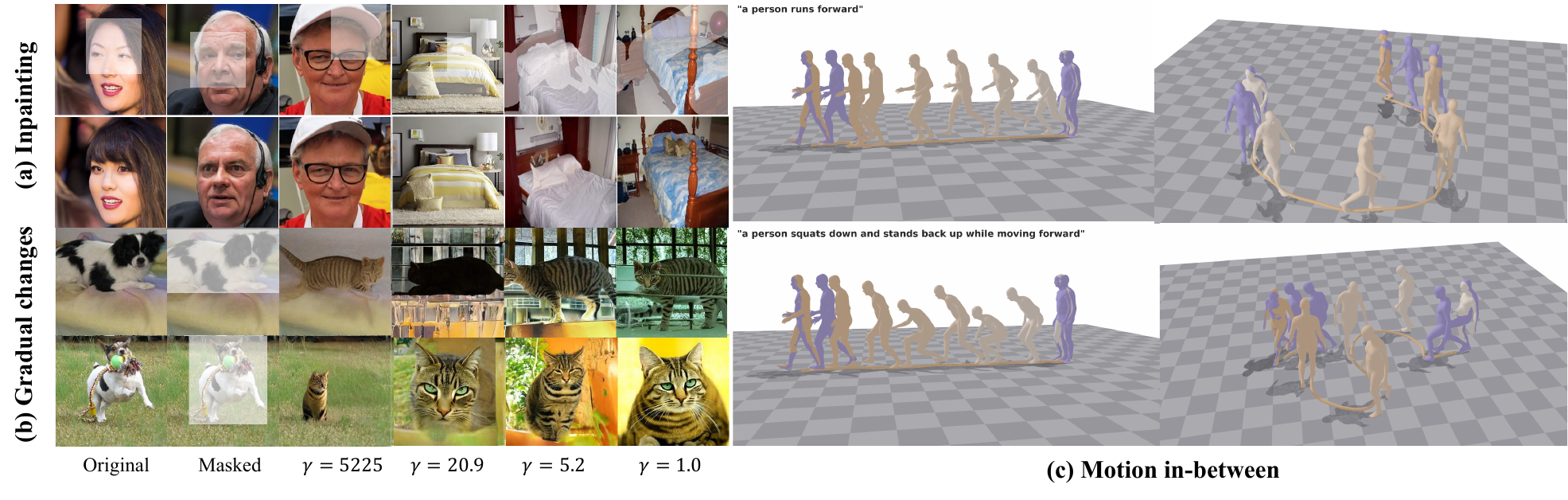}
	\caption{
    \textbf{(a)} Inpainting on FFHQ and LSUN Bedroom;
    \textbf{top}: masked input, \textbf{bottom}: result.
    \textbf{(b)} The $\gamma$ dial on one model: large $\gamma$ preserves the unmasked region, smaller $\gamma$ regenerates it progressively.
    \textbf{(c)} Motion in-betweening. Purple: keyframes, orange: generated. \textbf{Left}: same keyframes, different prompts (run, squat); \textbf{right}: long trajectories. More in Appendix~\ref{app:more_results}.
	}
\label{fig:qualitative1}
\end{figure}

\subsection{The construction}
\label{sec:inpaint_construction}
Let $M$ be a binary mask representing the region to be edited, define $\mathcal{G}_{1}=M$ and $\mathcal{G}_{2}=M^{c}$, and write $f:=|M|/d$ for the area fraction. Nothing depends on the shape, connectivity, or size of $M$, so an arbitrary free-form region is admissible. The partition is chosen at sampling time, since the denoiser receives a per-pixel level and has no representation of regions. 

Draw a single scalar TVR path $\tilde B_{1:T}$ from Definition~\ref{def:beta_thinning}, fix a deterministic pair $(\gamma_{1},\gamma_{2})$, and set 
$B_{t}^{(g)}=\gamma_{g}^{2}\tilde B_{t}$ with $g=1, 2.$ {We normalize the pair by (details in $\S$~\ref{app:pin})}
\begin{equation}
    f\gamma_{1}^{2}+(1-f)\gamma_{2}^{2}=1,
\label{eq:pixel_weighted_pin}
\end{equation}
which states that the pixel averaged variance still follows the nominal schedule, $\sum\limits_{g}(d_{g}/d)\mathbb{E}[B_{t}^{(g)}]=\bar\sigma_{t}^{2}$ where $d_{g}$ is the size of region $g$. 
{Eq.~\ref{eq:pixel_weighted_pin} is connected to the duality of $\S$~\ref{sec:duality}. Writing $\pi_g:=(d_g/d)\gamma_g^2$ for the share of the total variance held by region $g$, Eq.~\ref{eq:pixel_weighted_pin} says that the shares sum to one. In $\S$~\ref{sec:duality} the shares over time are Dirichlet distributed and independent of the total. Here the shares over space are fixed. Appendix~\ref{app:shape_allocation} gives the variant in which they are random, which coincides with ours on the mean path.}
Here $\gamma_{g}^{2}$ is a multiplier on the nominal level, so {Eq.~\ref{eq:pixel_weighted_pin} fixes only its pixel weighted average} and an individual region may exceed one.
Parameterizing by the level ratio between the two regions $\gamma:= \gamma_{1}/\gamma_{2}$, the pin gives
$\gamma_{2}^{2} = \frac{1}{f\gamma^{2}+1-f}$ and $ \gamma_{1}^{2}=\gamma^{2}\gamma_{2}^{2}.$
\begin{table}[t]
    \centering
    \caption{Quantitative results of motion in-betweening under the CondMDI evaluation protocol on HumanML3D with N=4640 samples, all methods are re-evaluated. $K$ is the number of keyframes randomly placed along the motion; keyframe error is the mean 3D position error over all 22 joints at the keyframes. OmniControl receives the root-joint of the $K$ keyframes instead of full joints.}
    \resizebox{\columnwidth}{!}{
    \begin{tabular}{c|c|c|cccccc}
    \Xhline{1pt}
         Method & Conditioning & NFE & FID$\downarrow$ & R-precision (Top-3)$\uparrow$ & Diversity $\rightarrow$ & Foot Skate Ratio $\downarrow$ & kf-err (root) $\downarrow$ & kf-err (all) \\
         \hline
         Ground Truth & -- & -- & -- & 0.771 & 9.36 & 0.072 & -- & -- \\
         \hline
         MDM + imputation~\cite{mdm} & $K=1$ & 1000 &0.865  &0.700  &8.47      &0.087& 0.800 &0.808     \\
         OmniControl (root-joint condition)~\cite{omni} & $K=1$ &  1000& 1.191     & 0.721  & 8.86  &\textbf{0.067} & \textbf{0.016} &0.166    \\
         CondMDI~\citep{CondMDI} & $K=1$ & 1000 &\underline{0.231} &{0.741} & 9.66      &0.089 &0.159 & \underline{0.161}       \\ 
         ACMDM + imputation~\cite{mengAbsoluteCoordinatesMake2025} & $K=1$ & 64 & 0.483 & \underline{0.744} & 9.46 & 0.093 & 0.116 &0.134              \\
         VPD (ours) & $K=1$ & 64   &\textbf{0.106} &\textbf{0.773} &9.37 &\underline{0.080} & \underline{0.042} & \textbf{0.057}    \\ 
         \hline
         MDM + imputation~\cite{mdm} & $K=5$ & 1000 & 1.733 & 0.730 & 8.26      &0.102 & 0.621  &0.627     \\
         OmniControl (root-joint condition)~\cite{omni} & $K=5$ & 1000 & 1.402     &0.747  &9.23   &\textbf{0.070} & \underline{0.051} & 0.165    \\
         CondMDI~\citep{CondMDI} & $K=5$ & 1000 &  \underline{0.083} & \underline{0.752} & 9.56      &0.091  & 0.070 &\underline{0.072}      \\ 
         ACMDM + imputation~\cite{mengAbsoluteCoordinatesMake2025} & $K=5$ & 64 &  1.338 & 0.741 & 8.91 & 0.129 & 0.060 & 0.074        \\
         VPD (ours) & $K=5$ & 64 & \textbf{0.038} & \textbf{0.779} & 9.51 & \underline{0.085}   &\textbf{0.022} & \textbf{0.032}   \\ 
         \hline
         MDM + imputation~\cite{mdm} & $K=20$ & 1000 & 0.479  & {0.773} &8.93   &0.091 & 0.255 &0.260     \\ 
         OmniControl (root-joint condition)~\cite{omni} & $K=20$ & 1000 & 0.933     & 0.758 &8.89  & \textbf{0.072} & 0.059 & 0.152     \\ 
         CondMDI~\citep{CondMDI} & $K=20$ & 1000 & \textbf{0.022} & {0.765} & 8.80      & 0.090 &\underline{0.035} &\underline{0.036}    \\ 
         ACMDM + imputation~\cite{mengAbsoluteCoordinatesMake2025} & $K=20$ & 64 & 0.073 & \textbf{0.781} & 9.00 &0.091 & \textbf{0.011} & \textbf{0.017}       \\
         VPD (ours) & $K=20$ & 64 & \underline{0.037} & \underline{0.773} & 9.24  &\underline{0.082}   & \textbf{0.011} & \textbf{0.017}      \\ 
    \Xhline{1pt}
    \end{tabular}
    }
    \label{tab:in_between}
\end{table}
A single parameter therefore moves the construction across three downstream tasks: generation at $\gamma=1$, where two regions are assigned the same variance budget; local editing at moderate $\gamma$, where the surroundings are partially regenerated; and inpainting with $\gamma \gg 1$, where $\gamma_{2}\to 0$. 
Multiplying a Gamma variate by a constant leaves the shape and divides the rate, $B_t^{(g)}\sim \mathrm{Ga}(A_t, b_t/\gamma_g^2)$, so the level ratio never enters the shape profile and the condition of $\S$~\ref{sec:VPD_fails} is imposed once on the scalar path. 
Because $\gamma_{g}$ doesn't depend on $t$, it cancels in $B_{t-1}^{(g)}/B_t^{(g)}$, so the removed fraction $\tilde w_t$ is common to both regions and monotonicity, exact coarsening, and Theorem~\ref{theorem_1} carry over unchanged. 

\subsection{Training}
\label{sec:inpaint_train}
At every training step we draw a fresh mask and level ratio. The ratio is $\gamma=1$ with probability $p_{\text{uni}}$, $\gamma=\gamma_{\text{cap}}$ with probability  $p_{\text{cor}}$, and otherwise log-uniform on $[1, \gamma_{\text{cap}}]$, where $\gamma_{\text{cap}}(f, \bar\sigma_t)$ is the largest ratio at which the low region stays above $\sigma_{\min}$ and the high region below $\tau\sigma_{\max}$ (Proposition~\ref{prop:gamma_cap}).
The model still trains to learn unconditional generation with $\gamma=1$, while $\gamma=\gamma_{\text{cap}}$ is the configuration specifically for the inpainting task~\cite{RAD, mayetTDPaintFasterDiffusion2025}. 
For images, $M$ is drawn from rectangles, free-form blobs, and strokes following LaMa, with area log-uniform on $[f_{\text{lo}}, f_{\text{hi}}]$ and complemented with probability $p_{\text{inv}}$. 
For motion, $M$ is a temporal mask drawn with equal probability from four masks: a contiguous span covering 20-80\% of frames, one to five random frames, a prefix of 10-50\%, or a regular grid of period $\text{Unif}\{2, \cdots, 10\}$ at random phases. 
For sampling, no modification of sampler is required. 
Note that there is no replacement step, the known coordinates are never pasted back, and \textit{preservation is carried by the path} (Appendix~\ref{app:sampling_details}).

\section{Related Works}
\paragraph{Per-region noise schedule}
A rapidly growing body of work relaxes the homogeneous noise schedule of standard diffusion process. 
In images, per-pixel or per-patch noise levels have been introduced independently for spatially variant denoising~\cite{pearlSVNRSpatiallyvariantNoise2023}, mask-based inpainting~\cite{RAD, mayetTDPaintFasterDiffusion2025}, inference-time editing control~\cite{levinDifferentialDiffusionGiving2025}, training-efficient patch-level noise~\cite{schusterbauerDenoisingFastSlow2026}, and fully asynchronous per-token noise as a joint diffusion~\cite{papaAsyncPatchDiffusionSpatiallyflexible2026}.
Along the temporal axis, TEDi~\cite{zhangTEDiTemporallyEntangledDiffusion2024} maps motion sequence time to diffusion time, and Diffusion Forcing~\cite{chenDiffusionForcingNexttoken2024} generalizes this to independent per-frame levels.
{Several of these methods report} a constraint {they} had to impose: on the total corruption~\cite{RAD, papaAsyncPatchDiffusionSpatiallyflexible2026}, or a cap on the disparity between regions~\cite{huAsynchronousDenoisingDiffusion2026}.
{Section~\ref{sec:inpaint} provides both, a normalization (Eq.~\ref{eq:pixel_weighted_pin}) and a closed-form cap on the ratio (Proposition~\ref{prop:gamma_cap}).}

\paragraph{Image inpainting and motion in-betweening}
Both generate from a partial observation, spatial or temporal, that must be preserved. Training-free inpainting imposes the observation at every step by replacement, projection, or guidance~\citep{RePAINT, DDNM, DDRM, MCG, chungDiffusionPosteriorSampling2024}, while training-based methods hold the observed region at timestep zero and finetune~\citep{RAD, mayetTDPaintFasterDiffusion2025}. Motion in-betweening follows the same split, by imputation~\citep{mdm} or by keyframe conditioning~\citep{CondMDI, omni} (extended discussion in Appendix~\ref{app:extended_related_works}). 
\section{Experiments}
\label{sec:experiment}
We evaluate VPD on FFHQ~\cite{FFHQ}, LSUN Bedroom~\cite{LSUN}, and ImageNet~\cite{ImageNet} for inpainting task with 256$\times$256 size images and HumanML3D~\cite{humanml3d} for motion in-betweening task. 

\subsection{Implementation Details}
We finetune the public guided-diffusion ADM models at $256\times 256$ (FFHQ, LSUN Bedroom, ImageNet)~\cite{dhariwalDiffusionModelsBeat2021}.
Two sets of parameters are trained: (i) a per-pixel conditioning adapter that mirrors the model's own scalar noise embedding and is initialized so that a spatially uniform noise map reproduces the frozen model exactly,  and (ii) LoRA factors of rank $16$~\cite{huLoRALowRankAdaptation2021} on every convolutional and linear weight of the model. We use Adam with learning rate $10^{-4}$, $\beta=(0.9, 0.999)$, no weight decay, $1$K warmup steps, gradient clipping at $1.0$, and an EMA of $0.9999$. The batch size is $32$ for FFHQ and $16$ for LSUN Bedroom and ImageNet. Following the RAD protocol, we train for $300$K steps on FFHQ and LSUN Bedroom and $800$K steps on ImageNet. 

For motion in-betweening,
we finetune the pretrained ACMDM~\cite{mengAbsoluteCoordinatesMake2025} on HumanML3D with LoRA of rank $16$ for 100K steps (Adam, learning rate $10^{-4}$, batch size 64). Keyframe regions are drawn from four masks (segments, random keyframes, prefixes, regular sparse pins) and the same $\gamma$ sampler is used with $\kappa=20$ and $\eta=0.06$.

\paragraph{Evaluation metrics.}
For image inpainting, we follow RAD protocol with Fr\'echet Inception Distance (FID) and LPIPS, over 1000 held-out images per mask type. We use three masks: box, wide strokes, and extreme.
For motion in-betweening, we follow the CondMDI protocol on the HumanML3D test split, and report FID, R-precision (top-3), Diversity, foot skate ratio, and keyframe error in meters. 
\subsection{Results}
\label{sec:result}
\paragraph{Image Inpainting.}
We follow the protocol of RAD, finetuning the same pretrained ADM checkpoint with LoRA. 
Table~\ref{tab:main_exp} reports FID and LPIPS on FFHQ, LSUN Bedroom, and ImageNet. VPD is best in 15 of 18 settings. 
Fig.~\ref{fig:qualitative1} (b) sweeps $\gamma$: the region outside the mask is progressively regenerated as $\gamma$ decreases, until at $\gamma=1$ the image is fully generated. 

\paragraph{Motion In-betweening.}
We follow the CondMDI protocol, conditioning on $K$ randomly placed keyframes.
Since ACMDM diffuses in a latent that spans four frames, one pinned latent fixes four consecutive frames. All baselines receive the same four-frame spans (single-frame results in Tab.~\ref{tab:in_between_v2}).\footnote{ACMDM diffuses in a latent with a temporal stride of four, so two keyframes that fall in the same four-frame window pin the same latent. With $K=20$, the keyframes occupy 15.6 distinct latents on average. All methods receive the same keyframes, but our model sees them at the resolution of its latent.}
Tab.~\ref{tab:in_between} shows that VPD reaches the lowest keyframe error at every $K$, by 2-4 times over CondMDI, while other metrics remain comparable. 
Fig.~\ref{fig:qualitative1} (c) shows that the in-between motion follows the text condition while satisfying both end keyframes. 
For more results, please check App.~\ref{app:more_results}.

\begin{figure}[t]
\begin{minipage}[t]{0.5\textwidth}
    \vspace{0pt}
    \captionof{table}{Training-distribution ablation, FID. Gen.: 50K unconditional samples at NFE 128. 
    $^\dagger$Our reimplementation on the two-region map.}
    \label{tab:abl}
    \resizebox{\linewidth}{!}{%
    \begin{tabular}{llcccc}
    \Xhline{1pt}
     Data & Model & Gen. & Box & Extreme & Wide \\ \hline
     \multirow{6}{*}{FFHQ}
     & ADM baseline & 13.9 & -- & -- & -- \\
     & VPD ($p_{\mathrm{cor}}=0.1$) & 15.6 & 21.6 & 26.7 & 21.7 \\
     & $p_{\mathrm{cor}}=0$ & 12.0 & 23.7 & 33.6 & 22.4 \\
     & $p_{\mathrm{cor}}=1$ & 13.5 & 21.5 & 28.2 & 21.7 \\
     & Perlin masks & 13.0 & 21.5 & 26.9 & 21.6 \\
     & AsyncPatch$^\dagger$ & 11.9 & 22.2 & 30.3 & 22.0 \\ \hline
     \multirow{3}{*}{LSUN}
     & ADM baseline & 5.7 & -- & -- & -- \\
     & VPD ($p_{\mathrm{cor}}=0.1$) & 3.0 & 16.0 & 17.1 & 15.8 \\
     & $p_{\mathrm{cor}}=1$ & 8.9 & 16.0 & 16.6 & 15.9 \\ \hline
     \multirow{3}{*}{ImageNet}
     & ADM baseline & 26.4 & -- & -- & -- \\
     & VPD ($p_{\mathrm{cor}}=0.1$) & 33.2 & 41.4 & 51.4 & 38.5 \\
     & $p_{\mathrm{cor}}=1$ & 48.6 & 41.6 & 54.3 & 39.7 \\
    \Xhline{1pt}
    \end{tabular}}
\end{minipage}\hfill
\begin{minipage}[t]{0.5\textwidth}
    \vspace{0pt}
    \includegraphics[width=\linewidth]{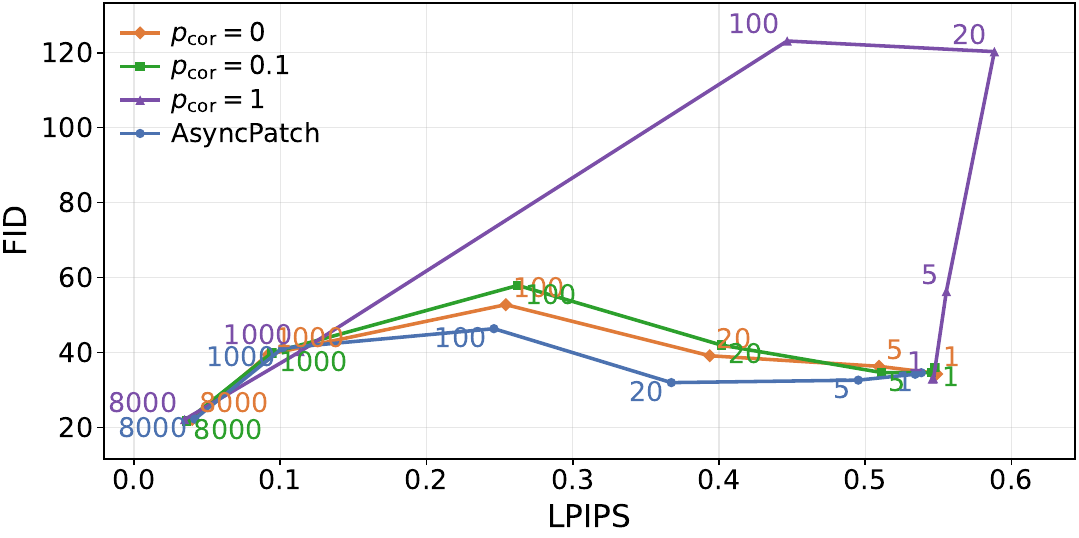}
    \captionof{figure}{FID vs.\ LPIPS to source as $\gamma$ decreases from 8000 to 1 on FFHQ. 
     }
    \label{fig:gamma_plane}
\end{minipage}
\end{figure}

\paragraph{Ablation study.}
We ablate three choices: the training distribution of $\S$~\ref{sec:inpaint_train}, the shape exponent $\eta$ of $\S$~\ref{sec:generalized_VPD}, and the stochasticity scale $\kappa$.
\textit{Training distribution.}
Table~\ref{tab:abl} varies the training distribution. Removing the endpoint probability ($p_{\text{cor}}=0$), or training with the reimplemented AsyncPatch sampler, which likewise has no endpoint, costs 6.9 and 3.6 FID on FFHQ extreme masks, while RAD's Perlin masks change no inpainting number. Therefore the gain does not come from the  mask family.
Training only at the endpoint ($p_{\text{cor}}=1$) matches the full mixture on box and wide masks, but its FID triples at intermediate $\gamma$ (Fig.~\ref{fig:gamma_plane}) and, on LSUN and ImageNet, it generates worse by 5.9 and 15.4 FID.
The continuum is therefore what makes editing possible and, on two of three datasets, what preserves generation.
\textit{Shape exponent.} Fig.~\ref{fig:degeneracy}(c) sweeps $\eta$ on motion in-betweening. The sufficient condition $A_1 > 1$ corresponds to $\eta \leq 0.141$, yet FID stays flat to $\eta=0.316$ ($A_1\approx 0.025$) and breaks at $\eta=0.5$.
What tracks the break is the fraction of realized levels clamped at $\sigma_{\text{min}}$:$3\%$ at $\eta=0.316$, $21\%$ at $0.5$ and $75\%$ at 1. 
The denoiser tolerates a small share of floored levels. $A_1>1$ is a condition under which the construction is guaranteed to be well behaved. 
\textit{Stochasticity.} Appendix Table~\ref{tab:kappa} varies $\kappa$ at sampling time on one checkpoint trained at $\kappa=5$. Across $\kappa$ values, FID varies by less than 0.1 at NFE 64 and 0.2 at NFE 4.
The randomness of the path does not affect quality, as Proposition~\ref{prop:magnitude} anticipates. We further discuss what the stochastic formulation contributes at $\S$~\ref{sec:discussion}.

\section{Conclusion and Discussion}
\label{sec:discussion}
\paragraph{Why a random variance}
The construction of $\S$~\ref{sec:inpaint} is deterministic, and the randomness of the path {has little effect on quality}. What the probabilistic framing supplied is {the structure behind this construction}: that the total budget and its allocation separate ($\S$~\ref{sec:duality}), {which motivates the normalization of $\S$~\ref{sec:inpaint_construction}}, and that the contrast belongs in the rate ($\S$~\ref{app:shape_allocation}).
{The latter} has no {deterministic} counterpart, since it concerns a quantity, the shape of the variance law, that a deterministic schedule does not possess.
{Empirically,} the training distribution must cover both the endpoint inference occupies and the continuum between it and homogeneous training ($\S$~\ref{sec:result}).
RAD and TD-Paint train only the former and AsyncPatch only the latter. Table~\ref{tab:abl} reproduces each choice within our model and shows what it loses.
\paragraph{Limitations}
The allocation of $\S$~\ref{sec:inpaint} is specified rather than learned by given masks. The framework separates the total budget from its allocation, but the temporal allocation carries no information the data can use ($\S$~\ref{sec:duality}) and the magnitude of the path's own randomness is bounded (Prop.~\ref{prop:magnitude}). 
The axis that remains open is the spatial direction, where the allocation is informative but must be supplied by conditions (Theorem~\ref{thm:elbo}). Learning it from a conditioning signal as $p_\phi(\gamma_g|c)$ for a sketch, or a prompt, requires no change to the construction, since $\gamma_g$ may depend on $c$ as long as it does not depend on $t$, which is the natural next step. A second limitation is that preservation is approximate where replacement methods are exact. 

\paragraph{Conclusion}
We promoted the variance of a diffusion process to a random variable and asked what follows. 
The total budget separates from its allocation, and the natural shared-rate construction {trades randomness of the path against a well-behaved low-noise regime}. 
A time-varying rate removes {this trade-off} while keeping every closed-form property, and the randomness itself is bounded and, empirically, does not affect quality. 
What remains is a single per-region construction, a scalar path rescaled {per region}, that one model uses for inpainting, local editing, and motion in-betweening.

\section{AI disclosure}
In this work, we used generative AI tools to help check mathematical claims, provide critical ingredients for proving, assist in writing and verifying proofs, provide feedback on the design of experiments and ablations, implement methods, and finding related works. 
We did not use generative AI tools to generate synthetic datasets, develop the conceptual framework, or clean or reformat datasets; translation and qualitative or thematic data analysis are not applicable to this work. 
Additionally, we used generative AI tools to edit parts of the paper for readability and grammar. 
We have reviewed all AI-assisted work. We take responsibility for the final content of this work, including text, claims, and artifacts produced with the aid of generative AI. 

\bibliography{iclr2027_conference}
\bibliographystyle{iclr2027_conference}

\newpage
\appendix
\begin{center}
    \Large \textbf{Appendix Table of Contents}
\end{center}
\vspace{10pt}

\addtocontents{toc}{\protect\setcounter{tocdepth}{2}}

\tableofcontents
\clearpage
\section{Extended Related Works}
\label{app:extended_related_works}
\paragraph{Per-region noise schedule}
A rapidly growing body of work relaxes the homogeneous noise schedule of the standard diffusion process.
In images, per-pixel or per-patch levels have been introduced independently for spatially variant denoising, where SVNR~\cite{pearlSVNRSpatiallyvariantNoise2023} gives each pixel its own time embedding inferred from the input noise.
{For inpainting, image-conditioned models such as Palette~\cite{palette} keep a single noise level for the whole image and condition on the masked image as an additional input.}
{In contrast,} RAD~\cite{RAD} and TD-Paint~\cite{mayetTDPaintFasterDiffusion2025} hold the observed region at timestep zero and train on Perlin or inpainting masks.
For inference-time editing control, {SDEdit~\cite{sdedit} noises the input to an intermediate level and denoises it, so that a single start level trades faithfulness to the input against realism.}
Differential Diffusion~\cite{levinDifferentialDiffusionGiving2025} assigns each pixel its own edit strength via a user provided change map, so that regions {re-enter} the generative process at different noise levels, while AsynDM~\cite{huAsynchronousDenoisingDiffusion2026} denoises prompt-relevant regions, identified from cross-attention at each step, on a slower timestep schedule {than} the rest of the image to improve text-image alignment.
Similarly, AsyncPatch~\cite{papaAsyncPatchDiffusionSpatiallyflexible2026} assigns every token an independent diffusion process and trains as a joint diffusion. 

\paragraph{Random noise levels}
Several works replace Gaussian noise by a heavy tail distribution~\cite{pandeyHeavyTailedDiffusionModels2024, shariatianDenoisingLevyProbabilistic2025, yoonScorebasedGenerativeModels2023}.
LIM~\cite{yoonScorebasedGenerativeModels2023} and DLPM~\cite{shariatianDenoisingLevyProbabilistic2025} drive the forward process by $\alpha$-stable Lévy increments.
Unlike Gamma family, which is closed under addition only at a common rate, stable laws are closed under addition at any scale, so nothing couples the rate to the schedule and the degeneracy of $\S$~\ref{sec:VPD_fails} does not arise. The price is infinite variance, under which a  pin of the form $\mathbb{E}[B_t]=\bar\sigma_t^2$ is undefined. 
t-EDM~\cite{pandeyHeavyTailedDiffusionModels2024} places a Gamma law on the precision rather than the variance (ours). Its Student-$t$ kernel is a Gaussian whose variance is divided by one Gamma draw shared across the whole trajectory. Precision-Gamma is conjugate to the Gaussian, which yields closed-form Student-$t$ marginals and heavy tails, while Variance-Gamma is not, which is why our posterior is GIG. What the variance side buys is additivity in time, and a path with the monotonicity and coarsening of $\S$~\ref{sec:main_vpd}-$\S$~\ref{sec:TVR}, whereas a single shared precision has no temporal structure. In the decomposition of Corollary~\ref{Cor:duality}, t-EDM randomizes the total and keeps the temporal allocation at the nominal schedule. $\S$~\ref{sec:inpaint} does in the opposite way, pinning the total and moving the allocation across spatial direction.

\paragraph{Image inpainting and motion in-betweening}
Both tasks generate from a partial observation that must be preserved. They differ only in the axis along which the observation is given, spatial for inpainting and temporal for in-betweening.

Diffusion inpainting divides into two approaches. Training-free methods treat the mask as an inverse problem and impose the observation at every reverse step with the schedule unchanged, by replacement~\cite{RePAINT}, by projection onto the range-null space~\cite{DDNM, DDRM}, or by guidance through a likelihood gradient~\cite{MCG, chungDiffusionPosteriorSampling2024, songScoreBasedGenerativeModeling2021}.
Preservation is exact by construction, and the masked region is generated at the same noise level as the context. 
{In the same setting, Growing Images~\cite{vilucchioGrowingImagesSpatial2026} studies the order in which the masked pixels are denoised, comparing parallel filling with progressive filling from the boundary inward. }
Training-based methods instead change what the model sees. RAD~\cite{RAD} and TD-Paint~\cite{mayetTDPaintFasterDiffusion2025} hold the observed region at timestep zero and fine-tune on that configuration, and LaMa~\cite{LaMa} is the non-diffusion reference whose mask families we adopt.
Our construction belongs to the second group, but trains on the continuum between homogeneous generation and the inpainting endpoint.

Motion in-betweening has followed the same division. MDM~\cite{mdm} in-betweens by imputation, replacing keyframe features at every step as RePaint does. CondMDI~\cite{CondMDI} trains a keyframe-conditioned model with randomly placed constraints, OmniControl~\cite{omni} conditions on joint trajectories through a control branch, and TEDi~\cite{zhangTEDiTemporallyEntangledDiffusion2024} and Diffusion Forcing~\cite{chenDiffusionForcingNexttoken2024} assign per-frame noise levels for autoregressive generation. 
All receive the constraint through the denoiser's input. The construction of $\S$~\ref{sec:inpaint} carries it in the noise level of the pinned frames instead, with the same pin and ratio as the spatial case.

\section{The Gamma--Beta Relation}
\label{app:gamma_beta}
\begin{lemma}[Gamma--Beta decomposition; the sufficiency direction of~\cite{CharacterizationGammaDistribution}]
\label{lem:gamma-beta}
    Let $A_1, A_2 > 0$ and $b > 0$, and let $G_1 \sim \mathrm{Ga}(A_1, b)$ and
    $G_2 \sim \mathrm{Ga}(A_2, b)$ be independent with the same rate $b$, where their density are
    $$
    f_{G_i}(g) = \frac{b^{A_i}}{\Gamma(A_i)}\, g^{A_i-1} e^{-bg}
    \quad \text{for } g > 0,
    \quad f_{G_i}(g) = 0 \quad \text{for } g \le 0.
    $$
    Then
    $$
    S := G_1 + G_2 \sim \mathrm{Ga}(A_1+A_2,\, b),
    \qquad
    R := \frac{G_1}{G_1+G_2} \sim \mathrm{Beta}(A_1, A_2),
    $$
    and $S$ and $R$ are independent.
\end{lemma}
\begin{proof}
    The map $\varphi(g_1,g_2) = \big(g_1+g_2,\ g_1/(g_1+g_2)\big)$ is a
    continuously differentiable bijection from $(0,\infty)^2$ onto the rectangle
    $(0,\infty)\times(0,1)$, with inverse $\psi(s,r) = \big(sr,\ s(1-r)\big)$, and
    $(S,R) = \varphi(G_1,G_2)$. Its Jacobian is
    $$
    \left| \det \frac{\partial(g_1, g_2)}{\partial(s, r)} \right|
    = \left| \det \begin{pmatrix} r & s \\ 1-r & -s \end{pmatrix} \right|
    = \big| -sr - s(1-r) \big| = s .
    $$
    By independence, the joint density of $(G_1, G_2)$ is the product of the
    marginals,
    $$
    f_{G_1,G_2}(g_1, g_2)
    = \frac{b^{A_1}}{\Gamma(A_1)} g_1^{A_1-1} e^{-bg_1}
      \cdot \frac{b^{A_2}}{\Gamma(A_2)} g_2^{A_2-1} e^{-bg_2}
    = \frac{b^{A_1+A_2}}{\Gamma(A_1)\Gamma(A_2)}\,
      g_1^{A_1-1} g_2^{A_2-1} e^{-b(g_1+g_2)}
    $$
    on $(0,\infty)^2$.
    Substituting $(g_1,g_2) = \psi(s,r)$ and multiplying by the Jacobian,
    \begin{align}
        f_{S,R}(s,r)
        &= \frac{b^{A_1+A_2}}{\Gamma(A_1)\Gamma(A_2)}
           (sr)^{A_1-1}\big(s(1-r)\big)^{A_2-1} e^{-bs} \cdot s \nonumber \\
        &= \underbrace{\frac{b^{A_1+A_2}}{\Gamma(A_1+A_2)}\,
           s^{A_1+A_2-1} e^{-bs}}_{=:\, p(s)}
           \cdot
           \underbrace{\frac{r^{A_1-1}(1-r)^{A_2-1}}{\mathrm{B}(A_1,A_2)}}_{=:\, q(r)}
           \nonumber
    \end{align}
    for $(s,r) \in (0,\infty)\times(0,1)$, using
    $\mathrm{B}(A_1,A_2) = \Gamma(A_1)\Gamma(A_2)/\Gamma(A_1+A_2)$. Because the
    domain is a rectangle, extending $p$ and $q$ by zero makes
    $f_{S,R} = p\,q$ hold on all of $\mathbb{R}^2$. Since $p$ and $q$ are
    probability densities, they are the marginals of $S$ and $R$, and
    $f_{S,R} = f_S f_R$ gives $S \perp R$. Specially, $p(s)=\mathrm{Ga}(A_1+A_2, b)$ and $q(r)=\mathrm{Beta}(A_1, A_2)$.
\end{proof}

\begin{corollary}[Additivity] 
If $\beta_s \sim \mathrm{Ga}(a_s, b)$ are independent with a common rate $b$, then 
$$
B_t = \sum_{s\leq t} \beta_s \sim \mathrm{Ga}(A_t, b) \text{ with } A_t=\sum_{s\leq t}a_s.
$$    
\end{corollary}
\begin{proof}
    Apply the first part of the Lemma~\ref{lem:gamma-beta} repeatedly.
\end{proof}

\begin{corollary}[The removed fraction is Beta]
\label{Cor:duality}
With $\beta_t$ and $B_{t-1}=\sum_{s< t}\beta_s$ as above, 
    $$
    w:= \frac{\beta_t}{B_t}=\frac{\beta_t}{\beta_t + B_{t-1}}\sim \mathrm{Beta}(a_t, A_{t-1}),\quad w\perp B_t.
    $$
\end{corollary}
\begin{proof}
    Set $G_1=\beta_t \sim \mathrm{Ga}(a_t, b)$ and $G_2=B_{t-1}\sim \mathrm{Ga}(A_{t-1}, b)$, which are independent because the $B_{t-1}$ does not involve $\beta_t$. Lemma~\ref{lem:gamma-beta} gives the $w=G_1/(G_1+G_2)\sim\mathrm{Beta}(a_t, A_{t-1})$ and $B_t=G_1+G_2\sim\mathrm{Ga}(A_t, b)$ are independent. 
\end{proof}

\section{Further discussion of Variance Path Diffusion construction ($\S$~\ref{sec:main_vpd})}
\label{app:vpd}

\subsection{Detailed derivation of reverse kernel.}
\begin{align*}
q(x_{t-1}|x_{t},x_{0},B_{t})&= \frac{q(x_{t}|x_{t-1},x_{0},B_{t})q(x_{t-1}|x_{0},B_{t})}{q(x_{t}|x_{0},B_t )}\\
&\propto q(x_{t}|x_{t-1},x_{0},\beta_{t})q(x_{t-1}|x_{0},B_{t-1})\\
&= \mathcal{N}(x_{t}; x_{t-1},\beta_{t}I)\mathcal{N}(x_{t-1};x_{0},B_{t-1}I)\\
&= \mathcal{N}(\tilde{\mu}_{t},\tilde \sigma_{t}^{2}I),
\end{align*}

with 
$$
\tilde\mu_t = \frac{\beta_t\, x_0 + B_{t-1}\, x_t}{B_{t}},\quad \tilde\sigma_t^2 = \frac{B_{t-1}\,\beta_t}{B_t}.
$$

\subsection{Variance posterior}
\label{sec:variance_posterior}
Because both the likelihood and the prior are conjugate in $B_{t}$, the posterior over the realized variance is available in closed form. Writing $r=\|x_{t}-x_{0}\|$,
$$
q(B_t \mid x_t, x_0)
\;\propto\; \underbrace{B_t^{-d/2}\, e^{-r^2/(2B_t)}}_{\text{Gaussian likelihood}} \cdot \underbrace{B_t^{A_t-1}\, e^{-b B_t}}_{\text{Gamma prior}}
= \mathrm{GIG}\!\left(\lambda = A_t - \tfrac{d}{2},\; \chi = r^2,\; \psi = 2b\right),
$$
where GIG denotes the generalized inverse Gaussian distribution. All moments of $B_{t}$ given $(x_{t},x_{0})$ are therefore ratios of modified Bessel functions, 
$$
\mathbb{E}[B_{t}^{s}|x_{t},x_{0}]=\left(\frac{r^{2}}{2b}\right)^{s/2} \frac{K_{\lambda+s}(r\sqrt{2b})}{K_{\lambda}(r\sqrt{2b})}.
$$
This is a property that only stochastic variance diffusion has. Given a clean image and a noisy observation, the noise level that produced it is a well-defined random variable with a tractable posterior. 
One application is the setting of SVNR~\cite{pearlSVNRSpatiallyvariantNoise2023}, where the noise level of a real image varies across pixels and must be estimated before denoising. The GIG posterior gives that estimate per region from the residual against the denoiser's prediction, without a separate estimator. We leave this to future work. 

\subsection{Path posterior: Gamma-Dirichlet duality}
\label{sec:duality}
Let $w_{1:t} := \left(\frac{\beta_1}{B_t}, \dots, \frac{\beta_t}{B_t}\right)$ denote the normalized allocation of the total budget across time. By the Gamma-Dirichlet duality, 
$$
w_{1:t} \sim \mathrm{Dir}(a_1,\dots,a_t) \quad\perp\quad B_t \sim \mathrm{Ga}(A_t, b).
$$
That is, the \textit{total} variance accumulated by time $t$ and its \textit{allocation} across the preceding steps are independent, and the change of variables $\beta_{1:t}\leftrightarrow(B_{t},w_{1:t})$ separates the path into these two factors. 

This separation propagates to the posterior. Since the forward likelihood depends on the path only through $B_{t}$, that is $x_{t}\perp w_{1:t}\mid(x_{0},B_{t})$, we obtain

\begin{align*}
q(B_{t}, w_{1:t}|x_{0},x_{t})&= \frac{q(x_{t}|B_{t},w_{1:t}, x_{0})q(B_{t},w|x_{0})}{q(x_{t}|x_{0})}\\
&\propto  q(x_{t}|x_{0},B_{t})\cdot q(B_{t},w_{1:t})\\
&=\underbrace{q(x_{t}|x_{0},B_{t})\mathrm{Ga}(B_{t};A_{t},b)}_{\text{depend on }B_{t}} \times \underbrace{\mathrm{Dir}(w_{1:t};a_{1},\cdots, a_{t})}_{\text{depend on } w_{1:t}},
\end{align*}

using in addition that the path prior is independent of the data, $q(B_{t},w_{1:t}\mid x_{0})=q(B_{t},w_{1:t})$, and that $q(x_{t}\mid x_{0})$ is constant in the variables of interest. Normalizing each factor gives 

$$
q(B_t \mid x_0, x_t) = \mathrm{GIG}\left(A_t - \tfrac d2, r^2, 2b\right), \qquad q(w_{1:t}\mid x_0, x_t) = \mathrm{Dir}(a_1,\dots,a_t).
$$

The two factors behave differently under observation. The first differs from its prior $\mathrm{Ga}(A_{t},b)$, so $(x_{0},x_{t})$ is informative about the total budget. The second, however, is identical to its prior $\mathrm{Dir}(a_{1},\cdots, a_{t})$, so the observation carries no information at all about how that budget was allocated across steps. 

Two consequences matter later. First, the entire variance path can be sampled given $(x_{0},x_{t})$ by drawing $B_{t}$ from the GIG posterior and the allocation from unchanged Dirichlet prior, which is what makes the ELBO of $\S$~\ref{app:elbo} exact. Second, the allocation is a design variable rather than something the data determines, and $\S$~\ref{sec:inpaint} exploits this by allocating variance across spatial regions instead of across time. 

This statement concerns a single observation. Observing the state at several times would constrain the ratios of the corresponding cumulative variances, and these ratios are functions of the allocation, so the allocation would no longer be conditionally independent of the data. This does not arise in our setting, since both training and sampling condition on one step at a time. 

\subsection{The reverse covariance}
\label{sec:reverse_covariance}
Equation~\ref{eq:reverse_kernel} is conditioned on both the path and the clean data. In generation neither is available. The sampler knows $B_{t}$ but must marginalize over $x_{0}$, and over the split $w$ that produced $B_{t-1}$ from $B_{t}$. Doing both yields the following.

\begin{lemma}[Law of total covariance]
\label{lem:total_cov}
For a random vector $X$ and a random variable $Y$,
$\mathrm{Cov}[X] = \mathbb{E}_Y[\mathrm{Cov}[X\mid Y]] + \mathrm{Cov}_Y[\mathbb{E}[X\mid Y]]$.
\end{lemma}
\begin{proof}
Let's define $M := \mathbb{E}[X\mid Y]$. The tower property gives $\mathbb{E}[XX^\top] = \mathbb{E}_Y[\mathrm{Cov}[X\mid Y]] + \mathbb{E}_Y[MM^\top]$ and $\mathbb{E}[X]\mathbb{E}[X]^\top = \mathbb{E}_Y[M]\mathbb{E}_Y[M]^\top$. Then $\mathrm{Cov}[X]=\mathbb{E}[XX^\top] - \mathbb{E}[X]\mathbb{E}[X]^\top = \mathbb{E}_Y[\mathrm{Cov}[X|Y]]+\mathrm{Cov}_Y[\mathbb{E}[X|Y]]$
\end{proof}

\begin{restatable}[\textbf{Stochastic-variance reverse moments}]{theorem}{StochasticVariance}
\label{theorem_1}
Let $\hat\mu_0$ and $\Sigma_0$ denote the mean and covariance of
$p(x_0 \mid x_t, B_t)$, and let the scalar $w \sim \mathrm{Beta}(a_t, A_{t-1})$
be independent of $x_0$ and of $B_t$ given $x_t$. Then the exact one-step
reverse moments are
$$
\mathbb{E}\big[x_{t-1}\mid x_t, B_t\big] = \bar w\,\hat\mu_0 + (1-\bar w)\,x_t,
\qquad \bar w = \mathbb{E}[w] = \frac{a_t}{A_t},
$$
$$
\mathrm{Cov}\big[x_{t-1}\mid x_t, B_t\big]
= \underbrace{c_1\,B_t I}_{\text{bridge noise}}
+ \underbrace{c_2\,\Sigma_0}_{\text{denoiser uncertainty}}
+ \underbrace{c_3\,(\hat\mu_0 - x_t)(\hat\mu_0 - x_t)^\top}_{\text{path uncertainty (rank one)}},
$$
with
$$
c_1 = \mathbb{E}[w(1-w)] = \frac{a_t A_{t-1}}{A_t(A_t+1)}, \quad
c_2 = \mathbb{E}[w^2] = \frac{a_t(a_t+1)}{A_t(A_t+1)}, \quad
c_3 = \mathrm{Var}[w] = \frac{a_t A_{t-1}}{A_t^2(A_t+1)}.
$$
\end{restatable}

\begin{proof}
Note that condition on $(x_t, B_t)$ two quantities remain random.
$x_0 \sim p(x_0\mid x_t, B_t)$ with mean $\hat\mu_0$ and covariance $\Sigma_0$. $w\sim \mathrm{Beta}(a_t, A_{t-1})$ is independent of $x_0$ and of $B_t$. The noise $z\sim\mathcal{N}(0,I)$ is independent of both. 
Let's rearrange the Eq.~\ref{eq:reverse_kernel} by writing $u := x_0 - x_t$, where $\mathbb{E}[u] = \hat\mu_0 - x_t =: \hat u$ and $\mathrm{Cov}[u] = \Sigma_0$ gives
\begin{equation}
x_{t-1} = x_t + w\,u + \sqrt{w(1-w)B_t}\,z .
\label{eq:thm1_recentred}
\end{equation}

\textbf{Mean.} Since $w\perp u$ and $\mathbb{E}[z]=0$,
$\mathbb{E}[x_{t-1}] = x_t + \mathbb{E}[w]\,\mathbb{E}[u] = \bar w\hat\mu_0 + (1-\bar w)x_t$.

\textbf{Covariance.} Note that
$$
\mathrm{Cov}[x_{t-1}|x_t,B_t]=\mathrm{Cov}\left[x_t+wu + \sqrt{w(1-w)B_t}z\right]=\mathrm{Cov}\left[wu+\sqrt{w(1-w)B_t}z\right]. 
$$
Define $P:=wu$ and $Q:=\sqrt{w(1-w)B_t}z$ then $\mathrm{Cov}[P+Q]=\mathrm{Cov}[P]+\mathrm{Cov}[Q] + \mathrm{Cov}[P, Q]+\mathrm{Cov}[P, Q]^\top$.
Note that $\mathrm{Cov}[P, Q]=\mathbb{E}[PQ^\top]-\mathbb{E}[P]\mathbb{E}[Q]^\top=0$ because $\mathbb{E}[Q]=\mathbb{E}[\sqrt{w(1-w)B_t}z]=\mathbb{E}[\sqrt{w(1-w)B_t}]\mathbb{E}[z]=0$ and $\mathbb{E}[PQ^\top]=\mathbb{E}[w\sqrt{w(1-w)B_t}uz^\top]=0$. Therefore, we only need to compute $\mathrm{Cov}[P]$ and $\mathrm{Cov}[Q]$.
Let's compute $\mathrm{Cov}[Q]$ first as follows:
$$
\mathrm{Cov}[Q]=\mathrm{Cov}\left[\sqrt{w(1-w)B_t}z\right]=\mathbb{E}\left[ w(1-w)B_tzz^\top \right]=\mathbb{E}[w(1-w)]B_t\mathbb{E}[zz^\top]=c_1B_t I.
$$
For $\mathrm{Cov}[wu]$, we need to apply Lemma~\ref{lem:total_cov} with $Y=w$. Then
$$
\mathrm{Cov}[wu]=\underbrace{\mathbb{E}_w[\mathrm{Cov}[wu|w]]}_{\text{(A)}}+\underbrace{\mathrm{Cov}_w[\mathbb{E}[wu|w]]}_{\text{(B)}}.
$$
(A). As $w$ is given, $\mathrm{Cov}[wu|w]=w^2\mathrm{Cov}[u]=w^2 \Sigma_0$ and $\mathbb{E}_w[w^2 \Sigma_0]=\mathbb{E}[w^2]\Sigma_0=c_2\Sigma_0$.

(B). Similarly, $\mathbb{E}[wu|w]=w\mathbb{E}[u]=w\hat u$, then $\mathrm{Cov}_w[w\hat u]=\mathrm{Var}[w]\hat{u}\hat{u}^\top = c_3 \hat{u}\hat{u}^\top$.

\end{proof}
Each term has a distinct origin. The first is the bridge noise of Eq.~\ref{eq:reverse_kernel}, the randomness that remains even when $x_{0}$ is known exactly. The second propagates the denoiser's uncertainty about $x_{0}$ through the interpolation, scaled by $w^{2}$ because the mean depends on $x_{0}$ with slope $w$. The third arises because $w$ itself is random. The reverse step knows the \textit{direction} it should move, namely toward $\hat{\mu}_{0}$, but not \textit{how far}, and that one-dimensional uncertainty produces a rank-one contribution along the residual. 

The coefficient ratios make the structure explicit:
$$
\frac{c_{3}}{c_{1}}=\frac{1}{A_{t}},\quad \frac{c_{2}}{c_{1}}= \frac{a_{t}+1}{A_{t-1}}
$$
The relative size of the path-uncertainty term depends only on the accumulated shape $A_{t}$, and in particular is independent of the data dimension $d$. The relative size of the denoiser-uncertainty term grows as the step becomes coarse (large $a_{t}$ relative to $A_{t-1}$), so the correction matters most in the few-step regime. Both vanish in the deterministic limit $\kappa \to \infty$, where $w$ concentrates on $\bar w$ and Theorem~\ref{theorem_1} reduces to the familiar VE ancestral kernel. 

The derivation of Theorem~\ref{theorem_1} used only three facts about $w$, namely that it is a scalar, that it is independent of $x_{0}$ given $(x_{t},B_{t})$, and that $B_{t-1}\leq B_{t}$. Therefore, under TVR construction ($\S$~\ref{sec:TVR}), all three hold for $\tilde w_{t}$, so Theorem~\ref{theorem_1} applies verbatim with 
$c_{1}=\mathbb{E}[\tilde w_{t}(1-\tilde w_{t})],\quad c_{2}=\mathbb{E}[\tilde w_{t}^{2}],\quad c_{3}=\mathrm{Var}[\tilde w_{t}],$
each available in closed form from the Beta moments of $V_{t}$. 

\begin{corollary}[\textbf{Containment of the deterministic sampler}]
\label{cor:containment}
    Fix a schedule $\bar\sigma_{1:T}$ and set $A_{t}=\kappa \phi_{t}, b=\kappa / \bar\sigma_{T}^{2}$ as in $\S$~\ref{sec:vpd_construction}. Then for every $\kappa > 0$,
$$
\mathbb{E}[B_t] = \bar\sigma_t^2, \qquad \bar w = \frac{a_t}{A_t} = 1 - \frac{\bar\sigma_{t-1}^2}{\bar\sigma_t^2},
$$
both independent of $\kappa$, while
$$
\mathrm{Var}[B_t] = \frac{\bar\sigma_t^4}{\kappa\phi_t} = O(\kappa^{-1}), \qquad c_3 = \mathrm{Var}[w] = \frac{a_tA_{t-1}}{A_t^2(A_t+1)} = O(\kappa^{-1}).
$$
Consequently $B_{t}\to \bar\sigma_{t}^{2}$ and $w\to \bar w$ as $\kappa \to \infty$, the rank-one term vanishes, and Theorem~\ref{theorem_1} reduces to the deterministic VE ancestral kernel $c_{1}B_{t}I + c_{2}\Sigma_{0}$ with constant $c_{1}=\bar w(1-\bar w),c_{2}=\bar w^{2}$.
\end{corollary}
\begin{proof}
    The two identities are immediate from $A_{t}=\kappa \phi_{t}$ and $b=\kappa / \bar \sigma_{T}^{2}$, in which $\kappa$ cancels. For the variances, $\mathrm{Var}[B_{t}]=A_{t}/b^{2}$ and $a_{t}, A_{t-1},A_{t}$ are all proportional to $\kappa$, so the numerator of $c_3$ scales as $\kappa^{2}$ and the denominator as $\kappa^{3}$. Convergence in probability follows from Chebyshev's inequality, the means being already equal to the limits.
\end{proof}

Two points are worth stating explicitly. First, the mean path and the mean interpolation weight are exactly the deterministic schedule at every $\kappa$, not only in the limit; $\kappa$ modulates the fluctuation around the schedule and nothing else. This is what allows $\kappa$ to be varied at sampling time while keeping results comparable. Second, because the deterministic sampler is recovered exactly rather than approximately, VPD cannot underperform its deterministic counterpart by construction. The baseline is a point of the family. 

Note that $\kappa$ acts as a single dial for the stochasticity of the path, leaving the mean path untouched. Corollary~\ref{cor:containment} in $\S$~\ref{sec:reverse_covariance} makes precise the sense in which $\kappa\to\infty$ recovers the deterministic VE sampler. 

\paragraph{Relation to prior work} The first two terms are the VE analogue of the optimal reverse variance characterized by Analytic-DPM~\cite{baoAnalyticDPMAnalyticEstimate2022}; as in that line of work, $\Sigma_{0}$ is a property of the data distribution and must be estimated, and we do so with a learned diagonal head. What is closed-form here is the \textit{mixing}. The coefficients $c_{1},c_{2},c_{3}$ follow from the path law alone. The third term has no counterpart in fixed-variance diffusion. It exists only because the noise level is itself a random variable, and it vanishes identically when the path is deterministic. 

\subsection{Score, denoiser, and the training objective}
Marginalizing the variance rather than conditioning on it yields a conditional score in closed form. From $q(x_{t}|x_{0})=\int\mathcal{N}(x_{t}|x_{0},BI)p(B)dB$,

\begin{align*}
\nabla_{x_{t}}\log q(x_{t}|x_{0})&=  \frac{\nabla_{x_{t}}q(x_{t}|x_{0})}{q(x_{t}|x_{0})}\\
&= \frac{\int \nabla_{x_{t}}\mathcal{N}(x_{t};x_{0},BI)p(B)dB}{q(x_{t}|x_{0})}\\
&= -(x_{t}-x_{0})\int \frac{1}{B} \frac{\mathcal{N}(x_{t};x_{0},BI)p(B)}{q(x_{t}|x_{0})}dB\\
&= -(x_{t}-x_{0})\mathbb{E}_{q(B_{t}|x_{t},x_{0})}[B_{t}^{-1}|x_{t},x_{0}]\\
&=-(x_{t}-x_{0}) \frac{\sqrt{2b}}{r} \frac{K_{\lambda-1}(\sqrt{2b}r)}{K_\lambda(\sqrt{2b}r)},
\end{align*}

with $\lambda = A_{t}- \frac{d}{2}$, using the GIG moment identity of $\S$~\ref{sec:variance_posterior}. Because the mixing variable is a scalar, the direction of the score is unchanged by marginalization; only its magnitude is modified. 

This expression is exact, but it is not what we train. For image-scale problems $\lambda=A_{t}-d/2$ is large and negative, and the Bessel ratio is numerically delicate in that regime. More importantly, marginalizing is unnecessary under a committed path, since $B_{t}$ is drawn by the forward process and therefore known. Conditioning on it restores an ordinary Gaussian smoothing problem, for which Tweedie's formula gives

$$
\mathbb{E}[x_{0}|x_{t},B_{t}]=x_{t}+B_{t}\nabla_{x_{t}}\log q(x_{t}|B_{t}),
$$
where $q_{B}$, is the marginal at fixed $B_{t}$. Two standard facts then apply: the minimizer of the squared error is the conditional mean, and by the identity above the conditional mean determines the score. Hence a single regression suffices, and we train a denoiser $\hat x_{\theta}$ with

$$
\mathcal{L}_{\text{denoiser}}=\mathbb{E}_{x_{0},B_{t},\epsilon}\left[\|x_{0}-\hat{x}_{\theta}(x_{0}+\sqrt{B_{t}}\epsilon, B_{t})\|_{2}^{2}\right].
$$

Conditioning on $B_{t}$ removes every special function from the training objective regardless of the law generating $B_{t}$. The argument above uses only that $q(x_{t}|x_{0},B_{t})$ is Gaussian. The path law and the denoiser are therefore separable, which is why a denoiser trained under one path law can be sampled under another without retraining, a property we use in $\S$~\ref{sec:TVR}. 

\subsection{Exact ELBO}
\label{app:elbo}
VPD admits a variational bound in which the path is an explicit latent variable. Let

\begin{align*} 
&\text{generative model:}\quad  p_\theta(x_{0:T}, \beta_{1:T}) = p(x_T)p_\theta(\beta_{1:T}\mid x_T)\prod_{t=1}^{T}p_\theta(x_{t-1}\mid x_t, \beta_t),\\
&\text{inference model:}\quad  q(x_{1:T}, \beta_{1:T}\mid x_0) = q(\beta_{1:T})\prod_{t=1}^{T}q(x_t\mid x_{t-1},\beta_t), 
\end{align*}

with $q(\beta_{1:T})=\prod_{t}\mathrm{Ga}(\beta_{t};a_{t},b)$ the fixed path prior. Because every conditional above is available in closed form, the bound decomposes exactly.
\begin{theorem}[\textbf{Exact ELBO}]
\label{thm:elbo}
$$
\log p_{\theta}(x_{0})\geq \mathcal{L}_{\text{rec}} - \mathcal{L}_{\text{diff}} - \mathcal{L}_{\text{prior}} + \mathcal{L}_{\text{path}},
$$
where

\begin{align*}
\mathcal{L}_{\mathrm{rec}} &= \mathbb{E}_{q}\big[\log p_\theta(x_0 \mid x_1, \beta)\big] \\
\mathcal{L}_{\mathrm{diff}} &= \sum_{t=2}^{T} \mathbb{E}_{q(\beta)\, q(x_t \mid x_0, B_t)} \Big[ \mathrm{KL}\big(q(x_{t-1} \mid x_t, x_0, \beta) \,\big\|\, p_\theta(x_{t-1} \mid x_t, \beta)\big) \Big] \\
\mathcal{L}_{\mathrm{prior}} &= \mathbb{E}_{q(\beta)} \Big[ \mathrm{KL}\big(q(x_T \mid x_0, \beta) \,\big\|\, p(x_T)\big) \Big] \\
\mathcal{L}_{\mathrm{path}} &= \mathbb{E}_{q(\beta)\, q(x_T \mid x_0, \beta)} \big[ \log p_\theta(\beta_{1:T} \mid x_T) \big] \;+\; H\big[q(\beta_{1:T})\big].
\end{align*}
\end{theorem}

\begin{proof} 
We can introduce inference model $q$ and derive inequality using Jensen inequality:
    $$
    \log p_\theta(x_0)=\log \mathbb{E}_q \left[ \frac{p_\theta(x_{0:T},\beta_{1:T})}{q(x_{1:T},\beta_{1:T}|x_0)} \right]\geq \mathbb{E}_{q}\left[ \log \frac{p_\theta(x_{0:T},\beta_{1:T})}{q(x_{1:T},\beta_{1:T}|x_0)} \right].
    $$
    Factorizing the inside of $\log$ gives
    \begin{align}
    \frac{p_\theta(x_{0:T},\beta_{1:T})}{q(x_{1:T},\beta_{1:T}|x_0)}&=\frac{p(x_T)p_\theta(\beta_{1:T}|x_T)\prod_{t}p_\theta(x_{t-1}|x_t,\beta_t)}{q(\beta_{1:T})\prod_t q(x_t |x_{t-1},\beta_t)} \nonumber \\
    &= \underbrace{\frac{p(x_T)\prod_tp_\theta (x_{t-1}|x_t, \beta_t)}{\prod_t q(x_t|x_{t-1},\beta_t)}}_{\text{mean chain given }\beta} \cdot \underbrace{\frac{p_\theta (\beta_{1:T}|x_T)}{q(\beta_{1:T})}}_{\text{path}} 
    \label{eq:elbo_eq}
    \end{align}
    Note that mean chain given $\beta$ term is exactly same as DDPM ELBO conditioned on $\beta$. Given the Markov property, we can derive $q(x_t|x_{t-1},\beta_t)=q(x_t|x_{t-1}, x_0, \beta_t)=\frac{q(x_{t-1}|x_t, x_0, \beta_t) q(x_t|x_0,\beta_t)}{q(x_{t-1}|x_0,\beta_{t-1})}$, then the numerator becomes 
    $$
    \prod_{t=1}^T q(x_t|x_{t-1},\beta_t)=q(x_T|x_{t-1},x_0,\beta_T)\prod_{t=2}^Tq(x_{t-1}|x_t, x_0,\beta_t)
    $$
    Now let's place it back to Eq.~\ref{eq:elbo_eq} then 
    $$
    \frac{p(x_T)\prod_{t}p_\theta(x_{t-1}|x_t,\beta_t)}{\prod_t q(x_t|x_{t-1},\beta_t)}=\frac{p(x_T)\prod_{t}p_\theta(x_{t-1}|x_t,\beta_t)}{q(x_T|x_0,\beta_{1:T})\prod_{t=2}^Tq(x_{t-1}|x_t,x_0,\beta_t)}.
    $$
    With the $\log$ the ELBO is derived as follows:
    $$
    \mathcal{L}= \mathbb{E}_{q}\left[ \underbrace{\log p_\theta (x_0|x_1, \beta)}_{\mathcal{L}_{\text{rec}}} + \underbrace{\log \frac{p(x_T)}{q(x_T|x_0, \beta)}}_{-\mathcal{L}_{\text{prior}}} + \underbrace{\sum_{t=2}^T \log \frac{p_\theta(x_{t-1}|x_t, \beta)}{q(x_{t-1}|x_t, x_0, \beta)}}_{-\mathcal{L}_{\text{diff}}} + \underbrace{\log \frac{p_{\theta}(\beta_{1:T}|x_T)}{q(\beta_{1:T})}}_{\mathcal{L}_{\text{path}}} \right]
    $$
    Each term can be further derived as
    $$
    \mathcal{L}_{\text{diff}}=-\sum_{t=2}^T \mathbb{E}_q\left[ \log \frac{q(x_{t-1}|x_t, x_0, \beta)}{p_\theta(x_{t-1}|x_t, \beta)} \right]=-\sum_{t=2}^T \mathbb{E}_q \Big[\mathrm{KL}\big(q(x_{t-1}|x_t, x_0, \beta)\|p_\theta(x_{t-1}|x_t, \beta)\big)\Big],
    $$
    \begin{align}
            \mathcal{L}_{\text{prior}}=-\mathbb{E}_q \left[\log \frac{p_T}{q(x_T|x_0, \beta)}\right]&= \mathbb{E}_{q(\beta)}\left[ \mathbb{E}_{q(x_T|x_0, \beta)} \left[\log \frac{q(x_T|x_0, \beta)}{p(x_T)}\right]\right]\nonumber\\ 
            &=\mathbb{E}_{q(\beta)}\Big[ \mathrm{KL}\big( q(x_T|x_0, \beta) \| p(x_T) \big) \Big], \nonumber
    \end{align}
    $$
    \mathcal{L}_{\text{path}}= \mathbb{E}_{q}\left[ \log \frac{p_\theta (\beta_{1:T}|x_T)}{q(\beta_{1:T})} \right] = \mathbb{E}_q[\log p_\theta(\beta_{1:T}|x_T)] + H[q(\beta_{1:T})]
    $$
\end{proof}

\paragraph{Diffusion term.}
Since $q$ and $p_{\theta}$ share the same covariance in Eq.~\ref{eq:reverse_kernel} and differ only in the mean, the per-step KL is
$$
\mathrm{KL}_{t}= \frac{\|\tilde \mu_{t}-\mu_{\theta}\|^{2}}{2 \tilde \sigma_{t}^{2}}=\frac{\beta_{t}}{2B_{t-1}B_{t}}\|x_{0}-\hat x_{\theta}(x_{t},B_{t})\|_{2}^{2} = \frac{1}{2B_{t}}\cdot \frac{w}{1-w}\|x_{0}-\hat x_{\theta}\|_{2}^{2}.
$$
The Gamma-Dirichlet duality of $\S$~\ref{sec:duality} lets us take the expectation over the split separately from the denoising error, because the denoiser's input depends on the path only through $B_{t}$:

\begin{align*}
&\mathbb{E}_{q}[\text{weight}\cdot\text{error}]=\mathbb{E}_{B_{t},\epsilon }\left[\mathbb{E}_{w|B_{t}}[\text{weight}]\cdot \underbrace{\text{error}(B_{t},\epsilon)}_{\text{independent to split}}\right],\quad \mathbb{E}\left[ \frac{w}{1-w}\right]= \frac{a_{t}}{A_{t-1}-1}
\end{align*}

The weight is finite if and only if $A_{t-1} > 1$. We show in $\S$~\ref{sec:VPD_fails} that under the shared-rate construction this condition fails on the majority of steps, proving that objective is not merely inconvenient but vacuous. In practice, therefore, we use the standard EDM weighting.

\paragraph{Prior term.}
With $q(x_{T}|x_{0},\beta_{1:T})=\mathcal{N}(x_{0}, B_{T}I)$ and $p(x_{T})=\mathcal{N}(0, \sigma_{\star}^{2}I)$,

$$
\mathrm{KL}= \frac{1}{2}\left[d \frac{B_{T}}{\sigma_{\star}^{2}}+ \frac{\|x_{0}\|_{2}^{2}}{\sigma_{\star}^{2}} -d  + d \log \frac{\sigma_{\star}^{2}}{B_{T}} \right],
$$
and since $B_{T}\sim \mathrm{Ga}(A_{T},b)$ has $\mathbb{E}[B_{T}]=A_{T}/b$ and $\mathbb{E}[\log B_{t}]=\psi^{(0)}(A_{T})-\log b$, the expectation is closed form:

$$
\mathcal{L}_{\mathrm{prior}} = \frac{1}{2}\left[\frac{d\, A_T}{b\,\sigma_\star^2} + \frac{\lVert x_0 \rVert^2}{\sigma_\star^2} - d + d\log \sigma_\star^2 - d\big(\psi^{(0)}(A_T) - \log b\big)\right].
$$

\paragraph{Path term.}
Two choices of path model are available: a fixed Gamma process, in which case $p_{\theta}(\beta|x_{T})=q(\beta)$ and $\mathcal{L}_{\text{path}}=0$; or an amortized generator $p_{\theta}(\beta_{1:T}|x_{T})$, optionally conditioned on a class label. In the amortized case, 
$$
\mathcal{L}_{\mathrm{path}} = \underbrace{\mathbb{E}_{q(\beta),\, x_T = x_0 + \sqrt{B_T}\epsilon}\big[\log p_\theta(\beta_{1:T} \mid x_T)\big]}_{\text{cross-entropy}} \;+\; \underbrace{\textstyle\sum_t \big[a_t - \log b + \log\Gamma(a_t) + (1-a_t)\,\psi^{(0)}(a_t)\big]}_{\text{Gamma entropy (constant)}}.
$$

An amortized generator must receive a conditioning signal. Without one it degenerates to a copy of the path prior. We derive this term for completeness, since it shows that the path can in principle be learned as a latent variable. We leave this direction as future works.

\subsection{What follows with \texorpdfstring{$A_1 > 1$}{A1 > 1}}
The coefficient of the path uncertainty term of Theorem~\ref{theorem_1} is $c_3 =\zeta_t^2 \mathrm{Var}[V_t]$, so its total magnitude along the chain is $\mathcal{M}:=\sum_t \mathrm{Var}[V_t]$. 

\begin{restatable}[\textbf{Total magnitude of the rank one term}]{proposition}{TotalCoeff}
\label{prop:magnitude}
On a fine grid,
$$
\mathcal{M} \to \log\frac{A_T(A_1+1)}{A_1(A_T+1)} \xrightarrow[\ A_T\to\infty\ ]{} \log\Big(1+\frac{1}{A_1}\Big),
$$
which is decreasing in $A_1$; hence $\mathcal{M} < \log 2$ whenever $A_1 > 1$.
\end{restatable}

\begin{proof}
    Since $a_{t}$ is the increment in $A$ and $A_{t-1}/A_{t}\to 1$ on a fine grid, the summand is $\big(A_{t}(A_{t}+1)\big)^{-1}\Delta A$, so $\mathcal{M}$ is a Riemann sum in $A$. Partial fractions give the anti-derivative $\log\frac{A}{A+1}$, which is bounded above by zero and tends to zero as $A\to\infty$, so the integral converges at the upper endpoint for every $\kappa$ including $\kappa=\infty$, and diverges at the lower endpoint as $A_{1}\to 0$. Therefore, 

    $$
\mathcal{M} \longrightarrow \int_{A_{1}}^{\kappa}\frac{dA}{A(A+1)} =\log\frac{\kappa(A_{1}+1)}{A_{1}(\kappa+1)} \;\xrightarrow[\ \kappa\to\infty\ ]{}\;\log\Big(1+\frac{1}{A_{1}}\Big).
$$
For $A_1 > 1$. total magnitude $\mathcal{M}$ has upper bound $\mathcal{M} < \log 2$.
\end{proof}
The total depends only on the endpoints and not on the interpolating profile, so a learned time profile can redistribute the path uncertainty but cannot increase it. And the construction with a large third therm of Theorem~\ref{theorem_1} is one that violates $A_1 >1$.

\subsection{Committed paths}
\label{app:committed_path}
Equation~\ref{eq:reverse_kernel} shows that \textit{conditioning on the variance path makes the entire reverse chain Gaussian.} 
This suggests the sampling scheme of the framework: draw the whole path $\beta_{1:T}$ once, and then run

$$
p_\theta(x_{0:T-1}\mid x_T, \beta_{1:T}) = \prod_{t=1}^{T} p_\theta(x_{t-1}\mid x_t, \beta_t),
$$

a chain in which every step is a Gaussian transition with known coefficients. 
We call this a \textit{committed path}. The stochasticity of the variance is resolved before generation begins, not interleaved with it. Committing has three benefits. The denoiser sees $B_{t}$ as a known conditioning input, so its training problem stays standard ($\S$~\ref{sec:reverse_covariance}); the reverse coefficients are available in closed form instead of requiring marginalization over an unknown $B_{t}$; and the forward marginals are matched exactly at every step by construction. 
The mean path used in all experiments of $\S$~\ref{sec:experiment} is the committed path with $\beta_t$ set to its expectation.

\section{Proofs of theorem, proposition, and corollary}
\label{app:proofs}
\subsection{Proof of Proposition~\ref{prop:end_bound}}
\EndPointBound*
\begin{proof}
Matching the schedule in expectation gives $A_t = b\bar\sigma_t^2$ with $b$
common to every $t$ (§~\ref{sec:main_vpd}). Taking the ratio at the two
endpoints cancels $b$, and only $\bar\sigma_1 = \sigma_{\min}$ and
$\bar\sigma_T = \sigma_{\max}$ remain. Neither $\kappa$, which enters through
$b$, nor the interior values $\bar\sigma_{2:T-1}$, nor $T$ appears.
\end{proof}

\subsection{Proof of Corollary~\ref{cor:antinomy}}
\antinomy*
\begin{proof}
    From $A_1 = b\sigma_{\min}^2$, the hypothesis gives $b > \sigma_{\min}^{-2}$.
Multiplying by $\sigma_{\max}^2$ and using $\kappa = A_T = b\sigma_{\max}^2$ gives $\kappa > \sigma_{\max}^2/\sigma_{\min}^2 = 1/\phi_1$, and $\mathrm{RSD}[B_T] = \kappa^{-1/2}$ then gives the second bound.
\end{proof}

\subsection{Proof of Proposition~\ref{prop:exact_marginals}}
\ExactMarginals*
\begin{proof}
By backward induction. If $X\sim \mathrm{Ga}(A, b)$ and $V\sim \mathrm{Beta}(A', A-A')$ are independent then $VX\sim\mathrm{Ga}(A',b)$, which follows from the Gamma representation of the Beta together with Lukacs' theorem. Scaling gives $c\mathrm{Ga}(A',b)=\mathrm{Ga}(A', b/c)$, and $\zeta_{t}=\frac{b_{t}}{b_{t-1}}$ by definition.
\end{proof}

\subsection{Proof of Proposition~\ref{prop:monoton_6}}
\Monotonicity*
\begin{proof}
Since $B_{t}>0$ almost surely, $B_{t-1}\leq B_{t}$ is equivalent to $\zeta_{t}V_{t}\leq 1$. Sufficiency is trivial since $V_{t}\in (0, 1)$. For necessity, suppose $\zeta_{t}>1$ then $\frac{1}{\zeta_{t}}\in(0, 1)$, and since the Beta density is positive on all of $(0, 1)$ we have $P(V_{t}> 1/\zeta_{t})>0$, so $B_{t-1}> B_{t}$  with positive probability.
\end{proof}

\subsection{Proof of Proposition~\ref{prop:exact_coarsening}}
\ExactCoarsening*

\begin{proof}
The first is a telescoping product. For the second, the Mellin transform of a Beta variable in our parameterization factors as a ratio, 
$$
\mathbb{E}[V_{s}^{\nu}]=\frac{\Gamma(A_{s-1}+\nu)\Gamma(A_{s})}{\Gamma(A_{s-1})\Gamma(A_{s}+\nu)}=\frac{g_{\nu}(A_{s-1})}{g_{\nu}(A_{s})},\quad g_{\nu}=\frac{\Gamma(A+\nu)}{\Gamma(A)},
$$
so independence gives a telescoping product,

$$
\mathbb{E}\left[ \prod_{s}V_{s}^{\nu} \right]=\prod_{s=t-k+1}^{t} \frac{g_{\nu}(A_{s-1})}{g_\nu(A_{s})}= \frac{g_{\nu}(A_{t-k})}{g_{\nu}(A_{t})},
$$
which is the $\nu$-th moment of $\mathrm{Beta}(A_{t-k},A_{t}-A_{t-k})$. Since both laws are supported on $[0, 1]$, equality of all integer moments determines the distribution.
\end{proof}

Proposition~\ref{prop:exact_coarsening} concerns a single transition, and equality of transitions does not by itself determine a joint law, since correlated blocks would reproduce the same marginals while giving different trajectory statistics. Let $\mathcal{T}=\{t_{0}< \cdots<t_{K}=T\}$ be a subgrid and let $P^{(j)}$ denote the product of the $V_{s}$ within block $j$. 
First, unrolling Definition~\ref{def:beta_thinning} writes the whole trajectory as a deterministic function $\Phi(B_{T},P^{(K)},\cdots, P^{(1)})$, and the path constructed directly on $\mathcal{T}$ is the same function of the corresponding inputs, so it suffices to compare the two input tuples. Second, each $P^{(j)}$ is a function of the $V_{s}$ in a single block, the blocks are disjoint, and $\{B_{T}\}\cup \{V_{s}\}$ are mutually independent by construction, so the tuple is a product measure whose marginals are given by Proposition~\ref{prop:exact_coarsening}. The two joint laws therefore coincide, and the model is projectively consistent under arbitrary, possibly non uniform, subsampling of the time grid.

\section{The Variance-Preserving formulation}
\label{app:vp}

The main formulation is written in Variance-Exploding (VE) convention of $\S$~\ref{sec:notation}, where the state is $x_t =x_0 +\sqrt{B_t}\epsilon$ and the accumulated variance budget $B_t$ is the random variable. However, most of the diffusion literature and pretrained models that we use for finetuning are built on the Variance Preserving (VP) convention $x_t =\sqrt{\bar{\alpha}_t }x_0+ \sqrt{1-\bar{\alpha}}_t \epsilon$~\cite{ddpm, RAD, dhariwalDiffusionModelsBeat2021}.

In this appendix, we provide the change of variables for both constructions: VPD in $\S$~\ref{sec:main_vpd}, and TVR $\S$~\ref{sec:TVR}.
The two conventions are related by a rescaling that holds sample by sample, for every draw of the random path and every draw of the noise, the VE state times a scalar is the VP state, with the same $x_0$ and the same $\epsilon$. This allows every later statement to be transported by substitution instead of re-derived. The rescaling itself is not new. It is the $x=s(t)(x_0 +\sigma(t)\epsilon)$ factorization of \citet{edm}, and the underlying fact that a diffusion process is determined by its signal-to-noise ratio, with the overall scale carrying no information, is due to ~\citet{kingmaVariationalDiffusionModels2023}, and ~\citet{songScoreBasedGenerativeModeling2021} established VE and VP families and their relation. 
We restate it only because those treatments take the noise level to be a deterministic schedule, whereas $B_t$ is random variable here, so the rescaling factor is not a known results in advance but a function of budget that particular trajectory drew. 

\subsection{The state map}
\label{app:vp_state_map}
Both conventions describe the same family of Gaussian up to a scale, so the map is fixed by matching the signal-to-noise ratio, following~\cite{edm}.

\begin{lemma}[Change of variables]
\label{lemma:change_of_variables}
    Fix any realization of the path $B_{1:T}$ and any noise draw $\epsilon$, and set 
    $$
    \bar\alpha_t = \frac{1}{1+B_t}, \quad s_t=\sqrt{\bar\alpha_t},
    $$
    then $x_{t}^{\text{VP}}:=s_tx_t^{\text{VE}}$ satisfies $x_t^{\text{VP}}=\sqrt{\bar\alpha_t}x_0+\sqrt{1-\bar\alpha_t}\epsilon$ with the same $\epsilon$.
\end{lemma}
\begin{proof}
    $s_t\sqrt{B_t}=\sqrt{B_t/(1+B_t)}=\sqrt{1-\bar\alpha_t}$ and $s_t=\sqrt{\bar\alpha_t}$ by definition.
\end{proof}

The lemma is an algebraic identity between two expressions for the same vector, not an equality of distributions, and it involves no expectations, no limit, and no approximation. 
Therefore, a trajectory simulated in one convention can be converted to the other at any step and converted back with no loss, allowing VPD samplers to run in either way. 
The map is a decreasing bijection of $(0,\infty)$ onto $(0, 1)$, whose SNR is 
$$
\mathrm{SNR}_t:= \frac{\bar\alpha_t}{1-\bar\alpha_t}=\frac{1}{B_t},
$$
so the accumulated budget is exactly the inverse signal-to-noise ratio. 
Every statement in the main text can be read as a statement about a random inverse-SNR process with a Gamma law.
The monotonicity of $B_t$ established in $\S$~\ref{sec:vpd_construction} becomes monotone decay of $\mathrm{SNR}_t$, and the terminal condition $B_T=\sigma_\star^2 $ becomes $\bar\alpha_T=(1+\sigma_\star^2)^-1$.

\subsection{The increment structure transfers}
In the VP convention the forward step is $x_t=\sqrt{1-\beta_t^{\text{VP}}}x_{t-1}+\sqrt{\beta_{t}^{\text{VP}}}\epsilon_t$ with $\beta_t^{\text{VP}}=1-\bar\alpha_t/\bar\alpha_{t-1}$. Substituting Lemma~\ref{lemma:change_of_variables},

$$
\beta_t^{\text{VP}}=1-\frac{1+B_{t-1}}{1+B_t}=\frac{B_t-B_{t-1}}{1+B_t}=\frac{\beta_t}{1+B_t},
$$
so the VP increment is the VE increment discounted by the current total. This gives the duality preserved.

\begin{proposition}[The increment structure transfers]
\label{prop:vp_increments}
Let $\tilde w_t = 1 - B_{t-1}/B_t$ be the removed fraction of $\S$~\ref{sec:tvr_reverse}, which is $w\sim\mathrm{Beta}(a_t,A_{t-1})$ under the shared rate and $1-\zeta_tV_t$ under the time-varying rate. In the two conventions the forward increments are
$$
\beta_t^{\mathrm{VE}} = \tilde w_t\,B_t,
\qquad
\beta_t^{\mathrm{VP}} = \tilde w_t\,(1-\bar\alpha_t),
$$
the same random fraction ($\tilde w$) applied to the current noise variance of each convention. In particular $\tilde w_t \perp \bar\alpha_t$ whenever $\tilde w_t \perp B_t$, which holds in both constructions.
\end{proposition}

\begin{proof}
The VE identity is the definition of $\tilde w_t$. For VP, $\beta_t^{\mathrm{VP}} = \beta_t^{\mathrm{VE}}/(1+B_t)$ by the increment identity above, and $B_t/(1+B_t) = 1-\bar\alpha_t$ by Lemma~\ref{lemma:change_of_variables}. Therefore
$$
\beta_t^{\text{VP}}=\frac{\beta_t}{1+B_t}=\frac{\beta_t}{B_t}(1-\bar\alpha_t)=\frac{B_t-B_{t-1}}{B_t}(1-\bar\alpha_t)=\tilde w_t (1-\bar\alpha_t).
$$
Independence transfers because $\bar\alpha_t = (1+B_t)^{-1}$ is a function of $B_t$ alone and  $\tilde w_t\perp B_t$ is Lemma~\ref{lem:gamma-beta} under the shared rate and is imposed by Definition~\ref{def:beta_thinning} under the time-varying rate.
\end{proof}
Every statement of the main text about $\tilde w_t$, the coefficient of Theorem~\ref{theorem_1} and the coarsening of Proposition~\ref{prop:exact_coarsening} holds in the VP convention with $B_t$ replaced by $1-\bar\alpha_t$.

\subsection{The reverse kernel}
Because the VP state is a deterministic rescaling of the VE state given the path, the reverse transition transport without a new derivation. 

\begin{proposition}[The reverse kernel of VP]
\label{prop:VP_reverse}
Conditioned on the path, the reverse kernel of $\S$~\ref{sec:vpd_reverse} in VP coordinates is
$$
q(x_{t-1}^{\text{VP}}|x_t^{\text{VP}}, x_0)=\mathcal{N}\left( \frac{\sqrt{\bar\alpha_{t-1}}\beta_t^{\text{VP}}}{1-\bar{\alpha_t}}x_0 + \frac{\sqrt{\alpha_t^{\text{VP}}}(1-\bar\alpha_{t-1})}{1-\bar\alpha_t}x_t^{\text{VP}},\tilde\beta_tI \right),
$$
where $\tilde\beta_t= \frac{1-\bar\alpha_{t-1}}{1-\bar\alpha_t}\beta_t^{\text{VP}}=w(1-\bar\alpha_{t-1})$.    
\end{proposition}
\begin{proof}
Let's define $\alpha_t^{\mathrm{VP}} := \bar\alpha_t/\bar\alpha_{t-1} = 1-\beta_t^{\mathrm{VP}}$. 
Multiplying the VE kernel of Eq.~\ref{eq:reverse_kernel} by $s_{t-1}$ and substituting $x_t^{\mathrm{VE}} = x_t^{\mathrm{VP}}/s_t$ gives 
mean $s_{t-1}w\,x_0 + (1-w)(s_{t-1}/s_t)\,x_t^{\mathrm{VP}}$ and 
covariance $s_{t-1}^2\,w(1-w)B_t\,I$. 
Now, let's match the coefficients.

For the coefficient of $x_0$, $\beta_t^{\mathrm{VP}} = w(1-\bar\alpha_t)$ by Proposition~\ref{prop:vp_increments}, so $\sqrt{\bar\alpha_{t-1}}\beta_t^{\mathrm{VP}}/(1-\bar\alpha_t) = s_{t-1}w$.

For the coefficient of $x_t^{\mathrm{VP}}$, $s_{t-1}/s_t = (\alpha_t^{\mathrm{VP}})^{-1/2}$, and $(1-\bar\alpha_{t-1})/(1-\bar\alpha_t) = (1-w)\,\bar\alpha_{t-1}/\bar\alpha_t = (1-w)/\alpha_t^{\mathrm{VP}}$ using $B_{t-1} = (1-w)B_t$. Hence,
$\sqrt{\alpha_t^{\mathrm{VP}}}(1-\bar\alpha_{t-1})/(1-\bar\alpha_t)=\sqrt{\alpha_t^{\mathrm{VP}}}\cdot(1-w)/\alpha_t^{\mathrm{VP}} = (1-w)/\sqrt{\alpha_t^{\mathrm{VP}}} = (1-w)\,s_{t-1}/s_t$.

For the covariance: $s_{t-1}^2(1-w)B_t = \bar\alpha_{t-1}B_{t-1} = 1-\bar\alpha_{t-1}$, so covariance is same as $w(1-\bar\alpha_{t-1})I$.
\end{proof}

\section{Further discussion of per-region extension \texorpdfstring{$\S$}{Section}\ref{sec:inpaint}}
\label{app:per_region}

This appendix supports $\S$~\ref{sec:inpaint}. 

\subsection{Details of Eq.~\ref{eq:pixel_weighted_pin}}
\label{app:pin}
By setting Eq.~\ref{eq:pixel_weighted_pin}, the pixel averaged variance follows the nominal schedule. Specifically, 

$$
\sum_g \frac{d_g }{d}\mathbb{E}[B_t^{(g)}]=\sum_g \frac{d_g }{d} \gamma_g^2 \mathbb{E}[\bar B_t]=\sum_g \frac{d_g }{d} \gamma_g ^2 \bar \sigma_t^2=\underbrace{(f \gamma_1^2+(1-f)\gamma_2^2)}_{=1\text{by Eq. ~\ref{eq:pixel_weighted_pin}}}\bar\sigma_t^2 
$$

{
Eq.~\ref{eq:pixel_weighted_pin} is a normalization and by setting it to one, the total mean of variance budget follows nominal variance. Replacing its right-hand side by a constant $c$ changes the pixel averaged variance to $c\,\bar\sigma_t^2$, which only rescales the nominal schedule by $\sqrt{c}$. Since the range of the schedule is a free choice, $c$ adds nothing.}

{Drawing the two region levels $\sigma_1$ and $\sigma_2$ independently does not remove the normalization either. For any pair we can define the nominal level by $\bar\sigma^2 := \frac{d_1}{d}\sigma_1^2+\frac{d_2}{d}\sigma_2^2$ and the multipliers by $\gamma_g := \sigma_g/\bar\sigma$, and Eq.~\ref{eq:pixel_weighted_pin} holds by construction. The denoiser receives only the per-pixel levels, so drawing $(\sigma_1,\sigma_2)$ directly and drawing $(\bar\sigma,\gamma)$ under Eq.~\ref{eq:pixel_weighted_pin} differ only in the joint density of the two levels. What Eq.~\ref{eq:pixel_weighted_pin} provides is the coordinate system $(\bar\sigma,\gamma)$ in which the training distribution of $\S$~\ref{sec:inpaint_train} is specified: the nominal level follows the law of the base model, and $\gamma$ is $1$, $\gamma_{\mathrm{cap}}$, or log-uniform between them. 
}

{To measure the effect of this training distribution, we replaced it by independent sampling of the two levels. B2 keeps the two atoms and draws the two levels independently otherwise. B1 draws them independently with no atoms. For full-body keyframes (Table~\ref{tab:pin}), keyframe error increases by 2 to 3\% for B2 and by 7 to 11\% for B1. FID changes sign across $K$.}

{We then let the mask vary over the frame-joint grid, so that each keyframe specifies a random subset of body parts. The two regions and the sampling of $\gamma$ are unchanged. Here the difference is large (Table~\ref{tab:pin2}). FID increases by 40 to 50\% for B2 and by 82 to 104\% for B1, and keyframe error by about 10\%. }

\begin{table}[t]
    \centering
\caption{{Training density ablation, motion in-betweening with full-body keyframes. Percentages are relative to pin.}}
\resizebox{\columnwidth}{!}{
\begin{tabular}{l cccccc}
\Xhline{1pt}
training density & FID $K=1$ & FID $K=5$ & FID $K=20$ & KF $K=1$ & KF $K=5$ & KF $K=20$\\
\hline
pin & 0.1063  & 0.0380  & 0.0374  & 0.0571 & 0.0323 & 0.0167 \\ 
\hline
B2 & 0.0913 ($-$14.1\%) &0.0388 (+2.1\%)  & 0.0354 ($-$5.3\%)   & 0.0585 (+2.5\%) & 0.0333 (+3.1\%) & 0.0170 (+1.8\%) \\ 
B1 &  0.0947 ($-$10.9\%)  & 0.0557 (+46.6\%) & 0.0361 ($-$3.5\%)  & 0.0632 (+10.7\%) & 0.0358 (+10.8\%) & 0.0178 (+6.6\%) \\
\Xhline{1pt}
\end{tabular}
}
\label{tab:pin}
\end{table}
\begin{table}[t]
    \centering
\caption{{Training density ablation, motion in-betweening with random body-part keyframes. Percentages are relative to pin.}}
\resizebox{\columnwidth}{!}{
\begin{tabular}{l cccccc}
\Xhline{1pt}
training density & FID $K=5$ & FID $K=20$ & FID rand & KF $K=5$ & KF $K=20$ & KF rand\\
\hline
pin & 0.0626 & 0.0332 & 0.0461 & 0.0469 & 0.0227 & 0.0382 \\
\hline
B2 & 0.0939 (+50\%) & 0.0466 (+40\%) & 0.0682 (+48\%) & 0.0519 (+11\%) & 0.0249 (+10\%) & 0.0421 (+10\%) \\
B1 & 0.1221 (+95\%) & 0.0604 (+82\%) & 0.0942 (+104\%) & 0.0526 (+12\%) & 0.0249 (+10\%) & 0.0427 (+12\%) \\
\Xhline{1pt}
\end{tabular}
}
\label{tab:pin2}
\end{table}

\subsection{Invariance of the path properties under region-wise rescaling}
\label{app:invariance}

\begin{proposition}[\textbf{Invariance}]
    Let $B_t^{(g)}=\gamma_g^2 \tilde B_t$ with $\gamma_g$ constant in $t$. Then monotonicity holds for all regions under the original condition $\zeta_t \leq 1$ (Proposition~\ref{prop:monoton_6}), exact coarsening holds per region with the Beta law of Proposition~\ref{prop:exact_coarsening} unchanged, and the effective removed fraction 
$$
\tilde w_t^{(g)}= 1 - \frac{B_{t-1}^{(g)}}{B_t^{(g)}}=1-\zeta_tV_t=\tilde w_t,
$$
is common to both regions. Therefore Theorem~\ref{theorem_1} applies to each with the same coefficients $c_1, c_2,$ and $c_3$. 
\end{proposition}
\begin{proof}
    $\gamma_g^2 $ is a positive constant and it is factored out of the equations. 
\end{proof}

Conditioned on $x_0$ and the removed fraction, the reverse kernel is 
$$
x_{t-1}^{(g)} = (1-\tilde w_t)\,x_t^{(g)} + \tilde w_t\,x_0^{(g)} + \sqrt{\tilde w_t(1-\tilde w_t)B_t^{(g)}}\;z^{(g)},
$$
in which the interpolation weight is a single scalar shared by the whole image and the ratio enters only through the injected noise scale. 

\subsection{Saturation and the start level}
\begin{proposition}[\textbf{Admissible level ratio}]
\label{prop:gamma_cap}
Let $\sigma_t^{(g)} := \gamma_g\bar\sigma_t$ with $(\gamma_1,\gamma_2)$ given by the pin, and write $S_t := (\tau\sigma_{\max}/\bar\sigma_t)^2$. The preserved region stays above the floor, $\sigma_t^{(2)} \ge \sigma_{\min}$, if and only if
$$
\gamma^2 \le \frac{(\bar\sigma_t/\sigma_{\min})^2 - 1 + f}{f},
$$
and the edited region stays within the trained range, $\sigma_t^{(1)} \le \tau\sigma_{\max}$, if and only if
$$
\gamma^2 \le \frac{S_t(1-f)}{1-S_t f} \quad \text{when } S_t f < 1,
$$
the latter holding for every $\gamma$ when $S_t f \ge 1$. We write $\gamma_{\mathrm{cap}}(f,\bar\sigma_t)$ for the largest $\gamma$ satisfying both.
\end{proposition}
\begin{proof}
Substitute $\gamma_2^2 = 1/(f\gamma^2+1-f)$ and $\gamma_1^2 = \gamma^2\gamma_2^2$ into each inequality and clear the positive denominator $f\gamma^2+1-f$; both become linear in $\gamma^2$.
\end{proof}

\begin{proposition}[\textbf{Saturation}]
\label{prop:saturation}
Under the pin, $\lim_{\gamma\to\infty}\gamma_1 = 1/\sqrt f$ and $\lim_{\gamma\to\infty}\gamma_2 = 0$.
\end{proposition}
\begin{proof}
From Eq. \ref{eq:pixel_weighted_pin}, $\gamma_1^2 = \gamma^2/(f\gamma^2+1-f) \to 1/f$ and $\gamma_2^2 = \gamma_1^2/\gamma^2 \to 0$. 
\end{proof}

The ratio is effectively a knob on the preserved region alone, since $\sigma^{(1)}$ approaches its ceiling quickly while $\sigma^{(2)}$ continues toward zero. The ceiling depends on the mask area, and it is larger for smaller masks. 
Since the denoiser is trained on a bounded range of levels, the operative out-of-distribution constraint is depending on the mask area. 

Let $\tau\sigma_{\max}$ be the largest level seen in training. By saturation described above, the region variance reaches $\bar\sigma_t/\sqrt{f}$, which exceeds $\tau\sigma_{\max}$ whenever $\bar\sigma_t > \tau\sigma_{\max}\sqrt{f}$, which can occur only when $f<1/\tau^2$. 
Capping $\gamma$ to stay in range does not help, because the pin then forces $\gamma_2^2 \geq (1-\tau^2f)/(1-f)$ and the preserved region is barely preserved. The remedy is to start the chain lower.

\begin{corollary}[\textbf{Start level}]
\label{cor:start_level}
The second condition of Proposition~\ref{prop:gamma_cap} is automatically satisfied at every step with $\bar\sigma_t \le \tau\sigma_{\max}\sqrt f$. A chain started at any $\bar\sigma_T' \le \tau\sigma_{\max}\sqrt f$ therefore admits every ratio $\gamma \ge 1$.
\end{corollary}
\begin{proof}
By Proposition~\ref{prop:saturation}, $\gamma_1\bar\sigma_t \le \bar\sigma_t/\sqrt f$ for every $\gamma$, and this is at most $\tau\sigma_{\max}$ when $\bar\sigma_t \le \tau\sigma_{\max}\sqrt f$. Every level of the chain is at or below its start, so the condition holds throughout if it holds at $\bar\sigma_T'$.
\end{proof}
Nothing is lost by starting lower. At $\bar\sigma_T^{'}$ the masked region sits at $\gamma_1\bar\sigma_T^{'}\to \tau\sigma_{\max}$, the top of the trained range, so it is regenerated as completely as from $\sigma_{\max}$.

\subsection{Sampling details}
\label{app:sampling_details}
Given an observation and a mask, we take the mean path $\tilde B_t =\bar\sigma_t^2$, choose the start level follows Corollary~\ref{cor:start_level} which is $\bar\sigma_T^{'}\leq \tau\sigma_{\max}\sqrt{f}$, fix a single $\gamma$ for the whole chain, form $B_t^{(g)}$ by the pin, initialize $x_T=x^{\text{obs}}+\sqrt{B_T^{(g)}}z$, and run the reverse chain of $\S$~\ref{sec:tvr_reverse}. Then the region-wise level {$\gamma_g\bar\sigma_t$ is clipped by $[\sigma_{\mathrm{min}}, \sigma_{\mathrm{max}}]$.} 
There is no replacement step, the known coordinates are never pasted back, and \textit{preservation is carried by the path}. 

\section{Shape allocation instead of the rate}
\label{app:shape_allocation}
Section~\ref{sec:inpaint} places the spatial allocation in the rate, where $B_t^{(g)}\sim \mathrm{Ga}\left(A_t, \frac{b_t}{\gamma_g^2}\right)$. The alternative way is to place it in the shape, which is the direct spatial analogue of the shared rate construction of $\S$~\ref{sec:main_vpd}. 
We record it because it is the natural first attempt, and because it meets the same obstacle of $\S$~\ref{sec:VPD_fails} again.

\subsection{Construction}
Give each region its own shape $A_t^{(g)}$ under the rate $b_t$, which is shared across the regions, and draw the group processes independently. Writing $S_t=\sum_g B_t^{(g)}$, the shared rate gives the spatial Gamma-Dirichlet duality:

$$
S_t \sim\mathrm{Ga}\left( \sum_g A_t^{(g)}, b_t \right),\quad \left( \frac{B_t^{(g)}}{S_t} \right)_g \sim \mathrm{Dir}\left( A_t^{(1)},\cdots, A_t^{(G)} \right),\quad S_t \perp \left( \frac{B_t^{(g)}}{S_t} \right)_g,
$$
so the total variance budget and its spatial allocation are independent, exactly as the total and the temporal allocation were in $\S$~\ref{sec:duality}. In this formulation, two properties follow that the rate route does not provide. 
First, the allocation becomes a latent variable. Being a Dirichlet factor independent of the total, it can be sampled, inferred, or amortized on a conditioning signal.
Second, the rank-one term of Theorem~\ref{theorem_1} becomes rank $G$. The removed fractions are now independent across regions, so the third term of Theorem~\ref{theorem_1} is $\sum_{g}c_3^{(g)}\rho^{(g)}(\rho^{(g)})^\top$, with $\rho^{(g)}$ the residual restricted to region $g$ and extended by zero. These are supported on disjoint coordinates and orthogonal. 

Writing the allocation as $A_t^{(g)}=A_tGs_g$ with $\sum_g s_g=1$ and matching the schedule in the pixel-weighted sense gives
$$
b_t = \frac{1}{\bar\sigma_t^2}\sum_g \frac{d_g}{d}A_t^{(g)},
$$
reduces to the scalar pin and matters when they are unequal, as in editing with a small mask. Without the weighting, changing the allocation would silently change the total level and confound the effect of allocation with a departure from the schedule. 

\subsection{Why it is not adopted}
The two allocation methods are equivalent on the mean path. Under the rate allocation, the level of region $g$ is $\gamma_g^2 \bar\sigma_t^2$ and under the shape allocation, it is $\mathbb{E}[B_t^{(g)}]=A_tGs_g/b_t=Gs_g\bar\sigma_t^2$. Because the mean path sets $\mathbb{E}[B_t]=A_t/b_t=\bar\sigma_t^2$. 
Setting $\gamma_g^2=Gs_g$ makes the two identical, and the pin $\sum_g(d_g/d)\gamma_g^2=1$ (Eq.~\ref{eq:pixel_weighted_pin}) becomes $\sum_g(d_g/d)Gs_g=1$. 
The difference is when the path is actually drawn.

Under the shape allocation method, a region with a small share has a small shape, $A_t^{(g)}=A_tGs_g$, and the condition $A_1>1$ of $\S$~\ref{sec:VPD_fails} now applies separately to every region. 
The region receiving less variance is pushed toward the collapse of Fig.~\ref{fig:degeneracy}. (b). The allocation is bounded below by the same inequality that governed the scalar path. Under the rate route the shape is $A_t$ for every region and every $\gamma$, so the condition is imposed once and the training draws are well behaved, including the inpainting endpoint at which the preserved region sits at $\sigma_{\min}$ by design. This is the reason $\S$~\ref{sec:inpaint} places the allocation in the rate. 

\begin{figure}[t]
	\centering
	\includegraphics[width=0.95\linewidth]{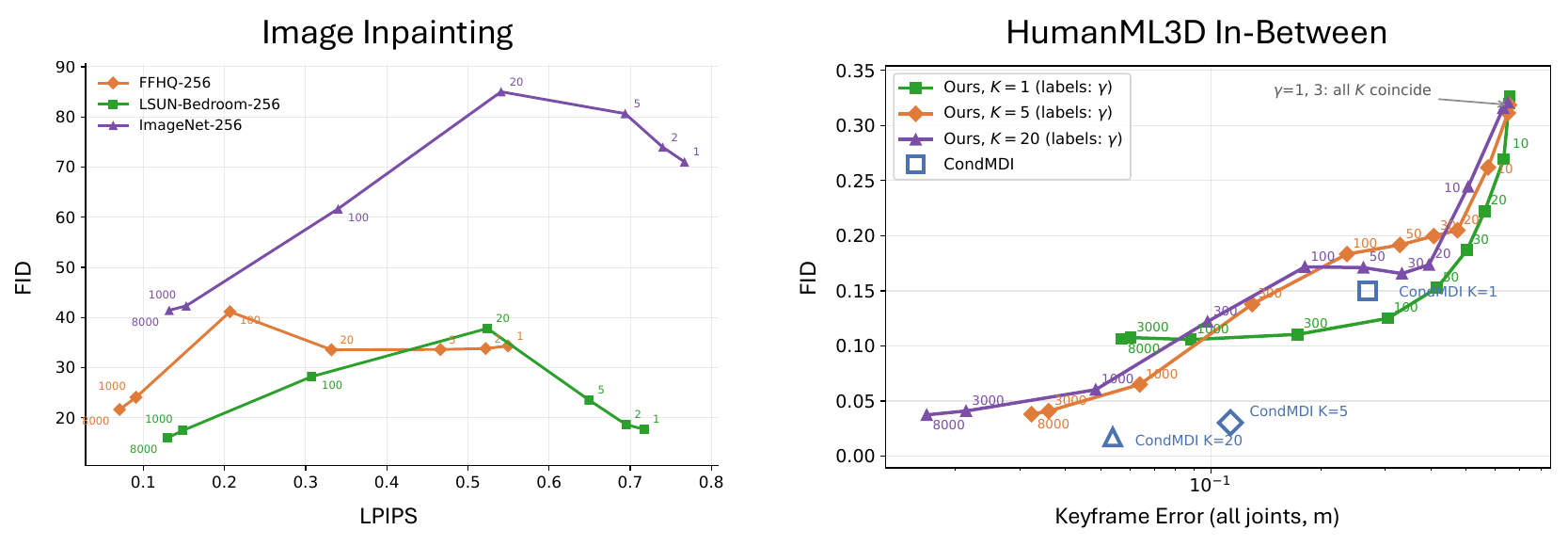}
	\caption{
    \textbf{$\gamma$ sweep for image inpainting (left) and motion in-between (right).} $\gamma=8000$ preserves outside contents while $\gamma=1$ is pure generation. As $\gamma$ decreases, both LPIPS and Keyframe error constantly increase. Note that at $\gamma=1$ all $K$ conditions merge into same unconditional generation points for motion in-between.
	}
\label{fig:inbetween_gamma_sweep}
\end{figure}

\begin{table}[t]
    \centering
\caption{Sampling-time $\kappa$ on FFHQ box inpainting, one checkpoint trained at $\kappa=5$. The model did not use Theorem~\ref{theorem_1} for the reported value.}
\begin{tabular}{l ccccccc}
\Xhline{1pt}
$\kappa$ & 5 & 10 & 20 & 40 & 80 & 320 & $\infty$ \\
$\mathrm{RSD}[B_T]$ & 0.447 & 0.316 & 0.224 & 0.158 & 0.112 & 0.056 & 0 \\
\hline
FID, NFE 4  & 27.77 & 27.62 & 27.58 & 27.57 & 27.56 & 27.59 & 27.63 \\
FID, NFE 64 & 21.62 & 21.60 & 21.57 & 21.55 & 21.55 & 21.55 & 21.54 \\
\Xhline{1pt}
\end{tabular}
\label{tab:kappa}
\end{table}

\section{More results}
\label{app:more_results}
\subsection{Hyperparameters}
\label{app:hparams}
We report hyperparameters for our experiments at Table~\ref{tab:hparams},~\ref{tab:hparams_dataset}, and ~\ref{tab:hparams_inference}.
\begin{table}[t]
\centering\small
\caption{Hyperparameters. The two settings share the construction and differ only where marked.}
\label{tab:hparams}
\resizebox{\linewidth}{!}{%
\begin{tabular}{llcc}
\toprule
& & Image (ADM, $256^2$) & Motion (ACMDM) \\
\midrule
\multicolumn{4}{l}{\emph{Noise-level}} \\
\quad level distribution & & $\ln\sigma\sim\mathcal{N}(P_{\mathrm{mean}},P_{\mathrm{std}}^2)$ & $t\sim\mathcal{U}(0,1)$ \\
\quad $P_{\mathrm{mean}}$, $P_{\mathrm{std}}$ & & $-1.2$, $1.2$ & -- \\
\quad $\sigma_{\min}$, $\sigma_{\max}$ & & $0.01$, $80$ & $0.002$, $80$ \\
\midrule
\multicolumn{4}{l}{\emph{Variance path (TVR)}} \\
\quad shape at $\sigma_{\max}$ & $\kappa=A_T$ & $5$ & $20$ \\
\quad shape exponent & $\eta$ & $0.06$ & $0.06$ \\
\midrule
\multicolumn{4}{l}{\emph{Region law}} \\
\quad homogeneous probability & $p_{\mathrm{uni}}$ & $0.3$ & $0.3$ \\
\quad endpoint probability & $p_{\mathrm{cor}}$ & $0.1$ & $0.1$ \\
\quad otherwise & $\gamma$ & \multicolumn{2}{c}{log-uniform on $[1,\gamma_{\mathrm{cap}}(f,\bar\sigma_t)]$} \\
\quad soft ceiling inside $\gamma_{\mathrm{cap}}$ $\gamma$ & $\gamma_{\mathrm{hi}}$ & $10^{4}$ & $10^{3}$ \\
\quad trained tolerance & $\tau$ & $2$ & -- \\
\quad area fraction & $f$ & log-uniform on $[0.02,0.85]$ & -- \\
\quad complement probability & $p_{\mathrm{inv}}$ & $0.15$ & -- \\
\quad mask families & & rect / blob / stroke & 4 temporal families \\
\midrule
\multicolumn{4}{l}{\emph{Optimization}} \\
\quad optimizer & & Adam, $\beta=(0.9,0.999)$, $\epsilon=10^{-8}$, no weight decay & Adam, $\beta=(0.9,0.99)$, $\epsilon=10^{-8}$, weight decay $10^{-5}$ \\
\quad learning rate & & $10^{-4}$ & $10^{-4}$ \\
\quad batch size & & 32 (FFHQ), 16 (LSUN, ImageNet) & 64 \\
\quad steps & & 300K (FFHQ, LSUN), 800K (ImageNet) & 100K \\
\quad warmup / grad.\ clip & & 1000 / 1.0 & -- / -- \\
\quad EMA & & 0.9999 & 0.9999 \\
\quad LoRA rank  & & 16& 16 \\
\bottomrule
\end{tabular}}
\end{table}

\begin{table}[t]\centering\small
\caption{Per-dataset settings. Everything not listed here is shared (Table~\ref{tab:hparams}).}
\begin{tabular}{lcccc}
\toprule
& FFHQ-256 & LSUN Bed. & ImageNet-256 & IN-256 (CFG) \\
\midrule
Baseline model & ADM/P2 94M & ADM 552M & ADM 552M & ADM 552M (cond.) \\
Batch size & 32 & 16 & 16 & 16 \\
Steps & 300K & 300K & 800K & 800K \\
Label dim & 0 & 0 & 0 & 1000 \\
Label dropout & 0 & 0 & 0 & 0.15 \\
\bottomrule
\end{tabular}
\label{tab:hparams_dataset}
\end{table}

\begin{table}[t]\centering\small
\caption{Inference. The start level is the total noise put inside the region;
outside stays at $\sigma_{\min}$ throughout.}
\begin{tabular}{llcc}
\toprule
& & Image & Motion \\
\midrule
Start level (inside) & $\sigma_{\mathrm{in}}$ & {$\sigma_{\max}=80$} & {$\sigma_{\max}=80$} \\
Start level (outside) & {$\sigma_{\mathrm{out}}$} & $\sigma_{\min}=0.01$ & $\sigma_{\min}=0.01$ \\
Function evaluations & NFE & $100$ & $64$ \\
Path at inference & & deterministic (mean) & deterministic (mean) \\
Classifier-free guidance & & -- & $2.0$ \\
$\gamma$ (editing / $\gamma$-plane) & & $1 \to 8000$ & $1 \to 8000$ \\
\bottomrule
\end{tabular}
\label{tab:hparams_inference}
\end{table}

\subsection{Additional Ablation Study}
\subsubsection{Few-step sweep}
{We provide the few-step sweep results in Table.~\ref{tab:few_steps}. DDNM and DPS use the same denoiser as VPD TVR but differ only in the sampler.  
VPD's few-step behavior comes from conditioning through the level map together with training that covers it. The preserved region enters the network at $\sigma_{\mathrm{min}}$ from the first step, while DDNM and DPS see pure noise and impose the observation afterwards. 
AsyncPatch$^\dagger$ is our model trained with AsyncPatch's level distribution (as in Table~\ref{tab:abl}), so it uses the same per-pixel level map and sampler. "w/ Thm C.2" uses the closed-form reverse covariance with the learned diagonal $\Sigma_0$ head and "w/o" uses the standard ancestral variance.
Furthermore, AsyncPatch uses the same map and sampler but rarely trains on a region held at the floor, which breaks at NFE 4.}

\subsubsection{Deterministic Training}
{To isolate path randomness in training, we retrained the FFHQ model with a near-deterministic path ($\kappa = 5000$, ${\rm RSD}[B_T]=\kappa^{-1/2}\approx 1.4\%$), as shown in Table~\ref{tab:det}. The regional allocation, $\gamma$ mixture, mask law, training steps and sampler are identical to VPD ($\kappa=5$). Both models are sampled on the mean path with the same sampler. At the reported setting, the two models are indistinguishable.}

{The stochastic path helps at NFE 4. This is consistent with the rest of the paper. Proposition~\ref{prop:magnitude} bounds the effect of the path randomness in sampling, and Table~\ref{tab:kappa} confirms it. 
The denoiser is conditioned on the realized level, so randomness in training acts only through the density of levels the denoiser sees where a random path broadens that density around the mean path.
The new comparison shows the same for training at the reported setting. The stochastic formulation contributes the analysis of Sections~\ref{sec:VPD_fails} and ~\ref{sec:TVR}, the reverse covariance of Theorem~\ref{theorem_1}, which matters most at few steps (Table.~\ref{tab:few_steps}), and the few-step gain above.} 

\subsection{Motion}
\begin{figure}[t]
	\centering
	\includegraphics[width=1\linewidth]{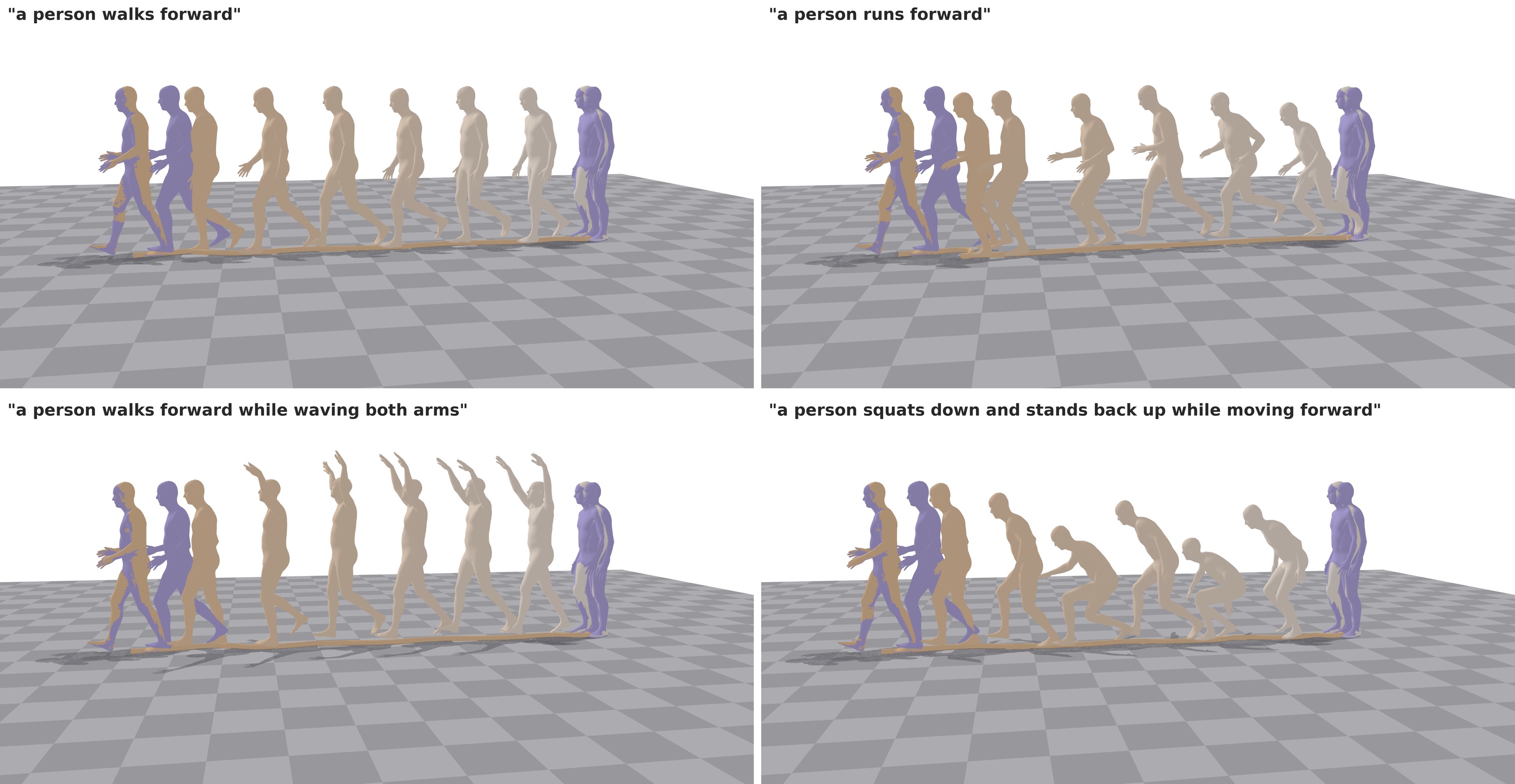}
	\caption{
    Different text-conditioned in-between generation with same keyframes (purple).
	}
\label{fig:text_sweep}
\end{figure}

\begin{figure}[h]
	\centering
	\includegraphics[width=1\linewidth]{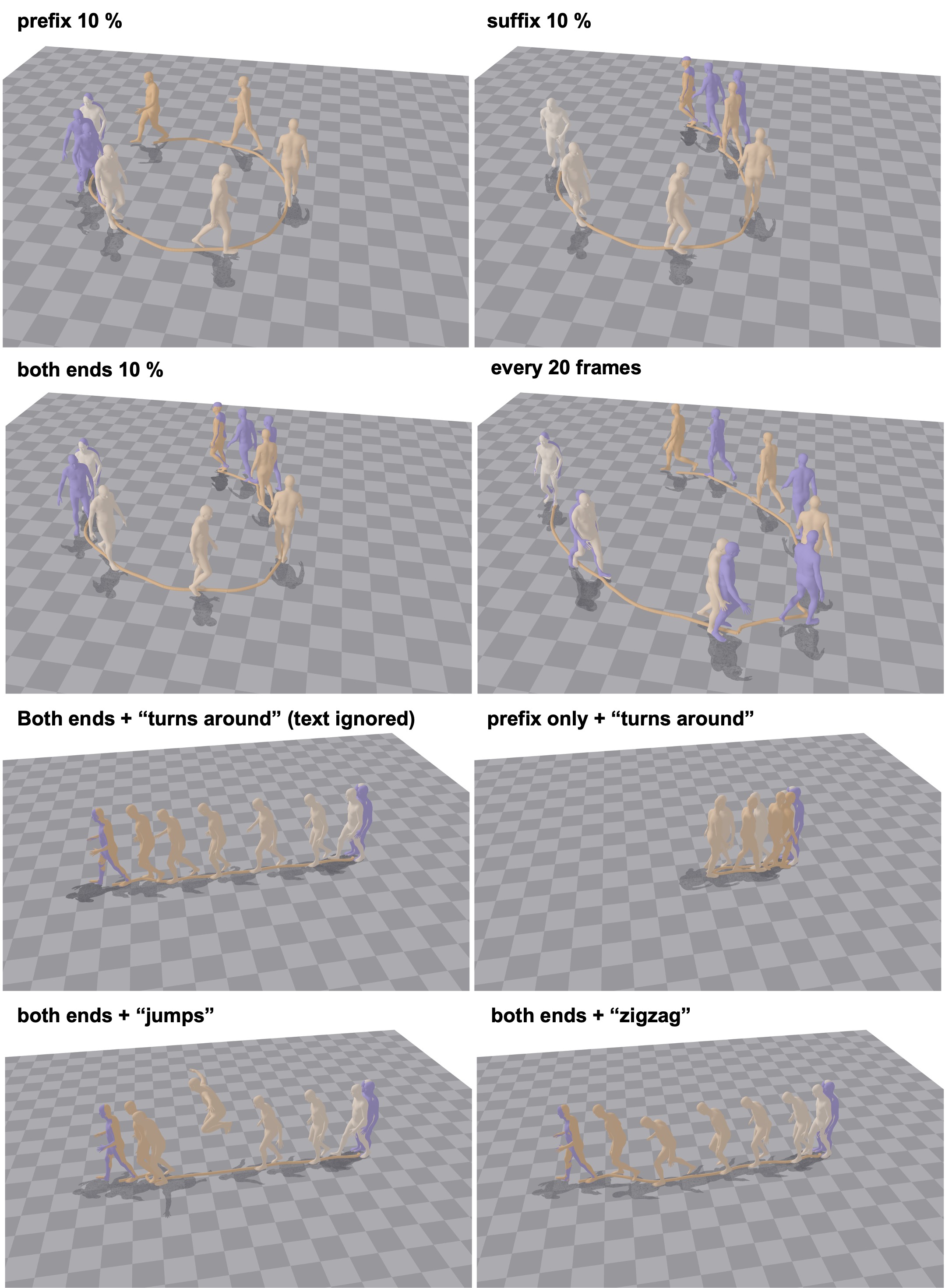}
	\caption{
    Purple: given keyframe poses (ground truth); orange: generated poses at the same frames, with the generated root trajectory on the floor. \textbf{Top:} Prefix, suffix, both-end, and every-20-frame pins (purple) on one clip with the same text. The pin layout alone selects prediction, lead-in, in-betweening, or trajectory following; the model and weights are identical.
    \textbf{Bottom:} Text vs. keyframes. Conflicting text is overridden by end pins (left), followed when the future is free (second), and realized inside the pins when compatible (e.g., jump, zigzag).
	}
\label{fig:motion_constraint}
\end{figure}

Table~\ref{tab:in_between_v2} compares single-keyframe conditioning with the four-consecutive-frame conditioning ($\dagger$) that our latent model requires.
The additional frames lower every baseline's keyframe error and, for MDM and OmniControl at $K\geq 5$, improve FID as well. We report the $\dagger$ rows in the main text so that all methods receive the same information. On keyframe error, this is the more favorable for the baselines. 
Fig~\ref{fig:text_sweep} conditions on the prefix and suffix keyframes and varies the text prompt. VPD follows the text in the in-betweening segment while satisfying the keyframes at both ends. 
Fig~\ref{fig:motion_constraint} shows what happens when the two conditions conflict.
With keyframes pinned at both ends and the prompt "turns around", the keyframes win and the text is ignored, which is expected as we assign low variance budget at keyframes making hard to change. With a compatible prompt such as "jumps" or "zigzag", both are satisfied. When only a prefix is pinned, the future is unconstrained and the model follows "turns around" as well. 

\subsection{Image}
\begin{figure}[h]
	\centering
	\includegraphics[width=1\linewidth]{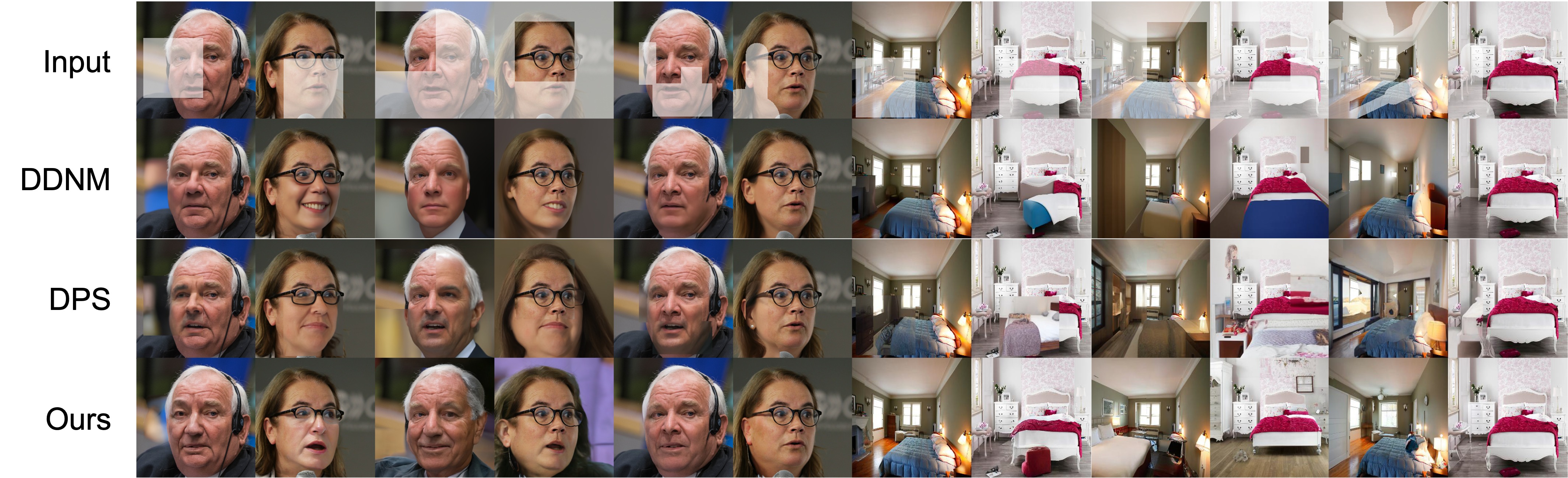}
	\caption{
     Qualitative comparison with DDNM~\cite{DDNM}, DPS~\cite{chungDiffusionPosteriorSampling2024}, and VPD (ours). For DDNM and DPS, we use our finetuned ADM model with 100 NFE same as VPD. 
	}
\label{fig:comp}
\end{figure}

\begin{figure}[h]
	\centering
	\includegraphics[width=1\linewidth]{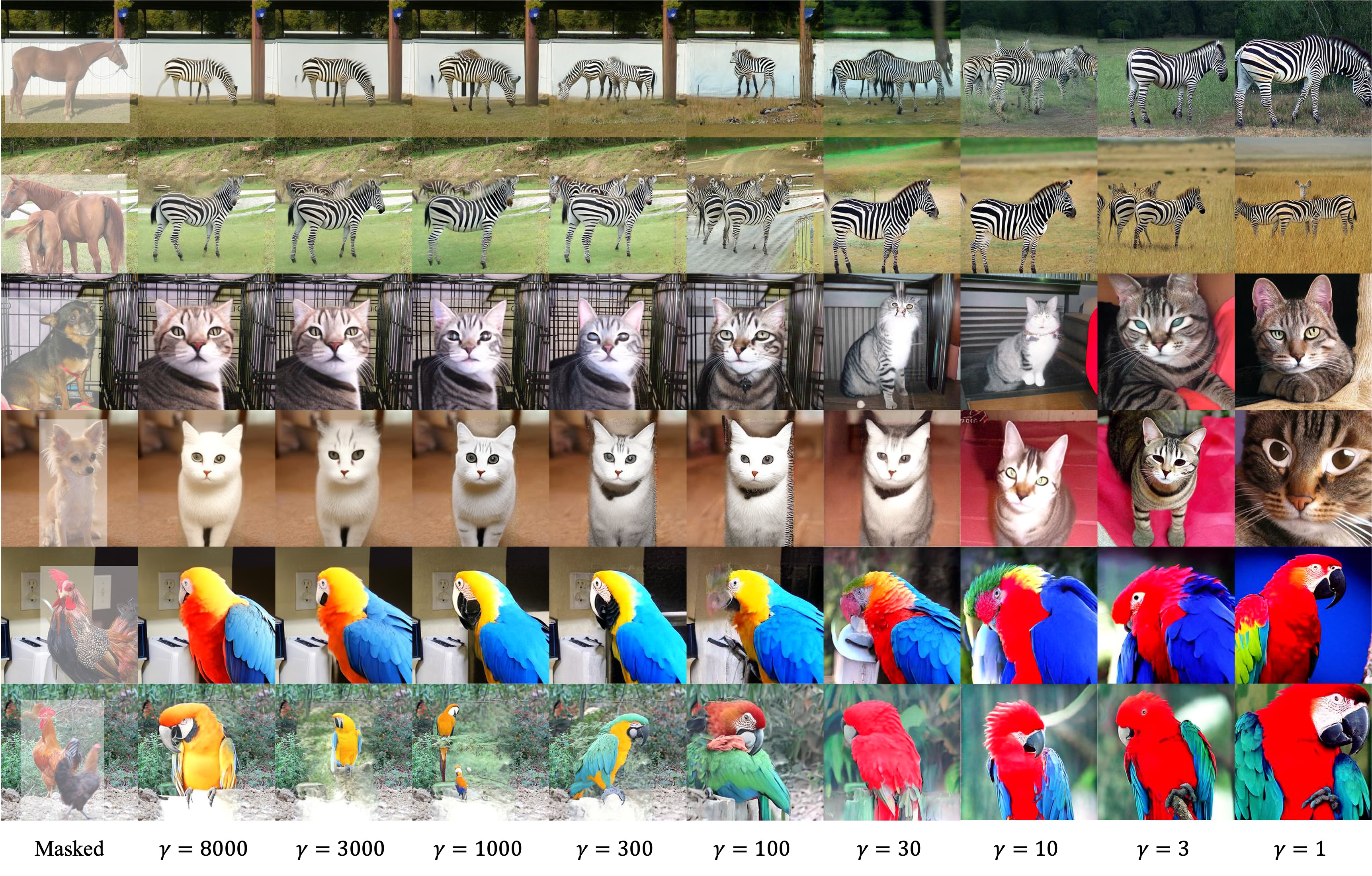}
	\caption{
     Gradual editing on ImageNet 256 with classifier-free guidance: horse to zebra (rows 1-2), dog to cat (rows 3-4), and bird to macaw (rows 5-6). Column 1 shows the input with the mask; columns 2-10 sweep $\gamma$ from 8000 to 1. Higher $\gamma$ preserves more of the region outside the mask, and $\gamma=1$ is full regeneration. The two levels follow from $\gamma$ and the mask area through the pin (Eq~\ref{eq:pixel_weighted_pin}). 
	}
\label{fig:gradual_changes}
\end{figure}

\begin{figure}[h]
	\centering
	\includegraphics[width=0.95\linewidth]{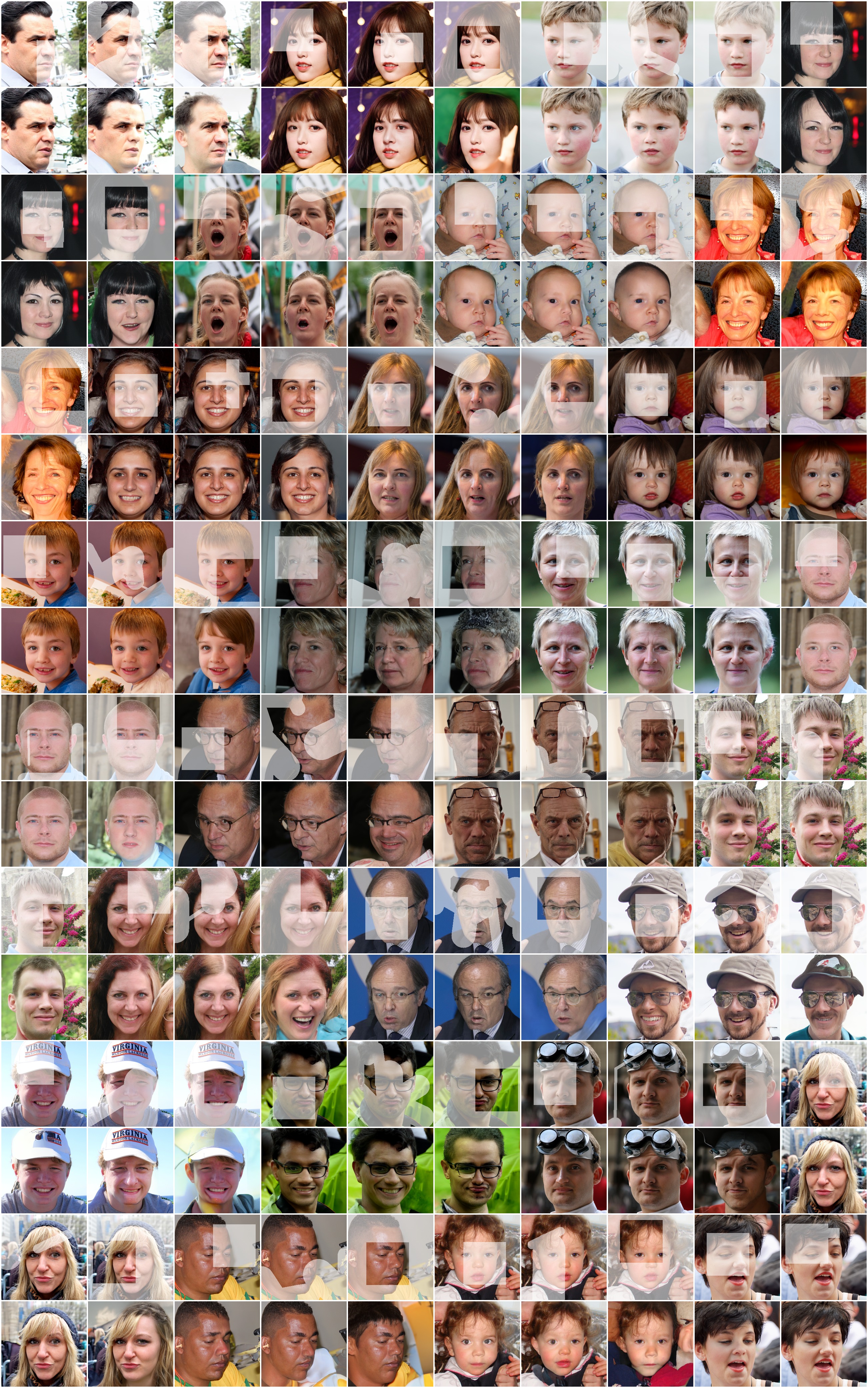}
	\caption{
     FFHQ inpaint grid with NFE=100. 
	}
\label{fig:ffhq_inpaint_grid}
\end{figure}

\begin{figure}[h]
	\centering
	\includegraphics[width=0.95\linewidth]{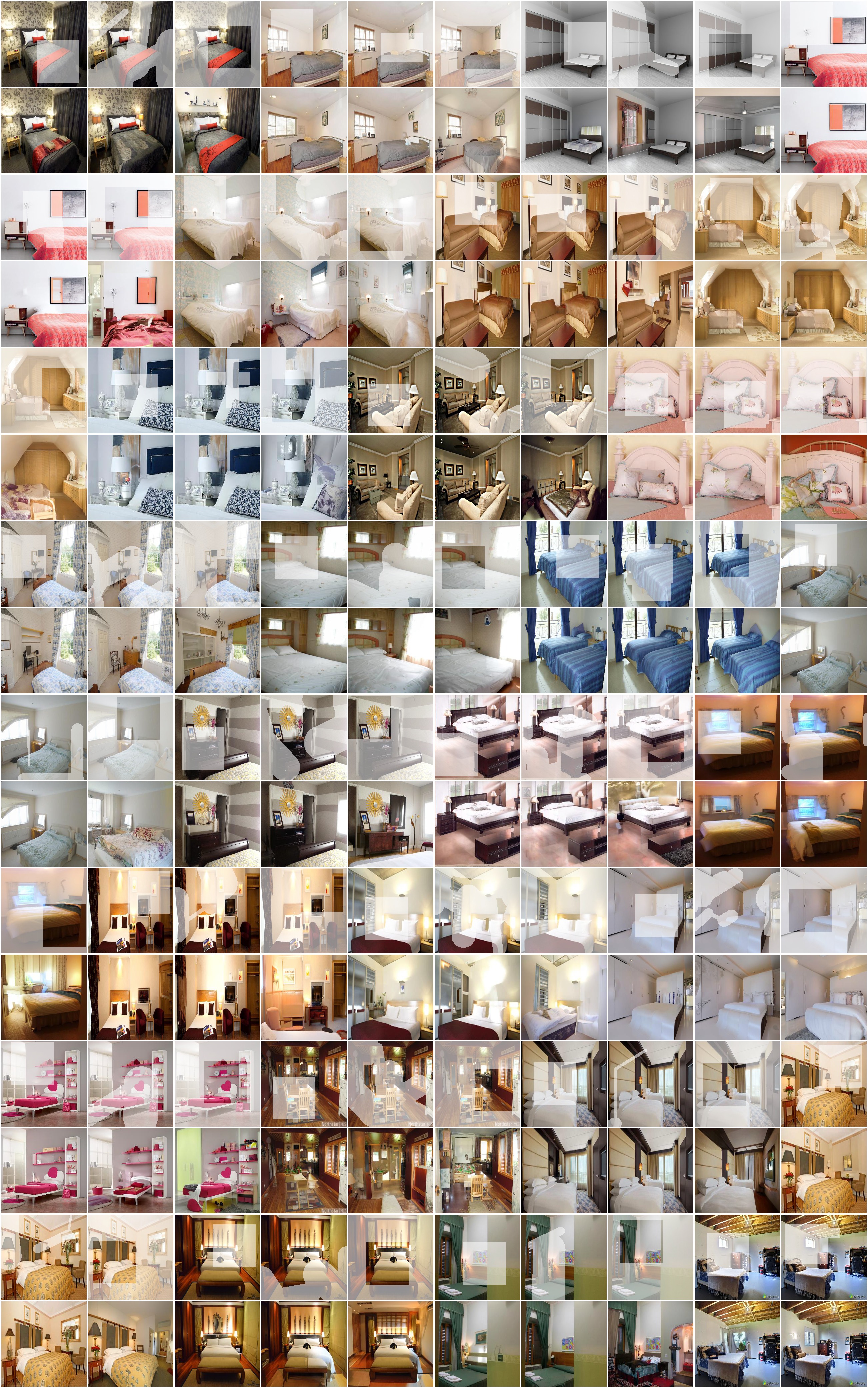}
	\caption{
     LSUN Bedroom inpaint grid with NFE=100. 
	}
\label{fig:lsun_inpaint_grid}
\end{figure}

\begin{figure}[h]
	\centering
	\includegraphics[width=0.95\linewidth]{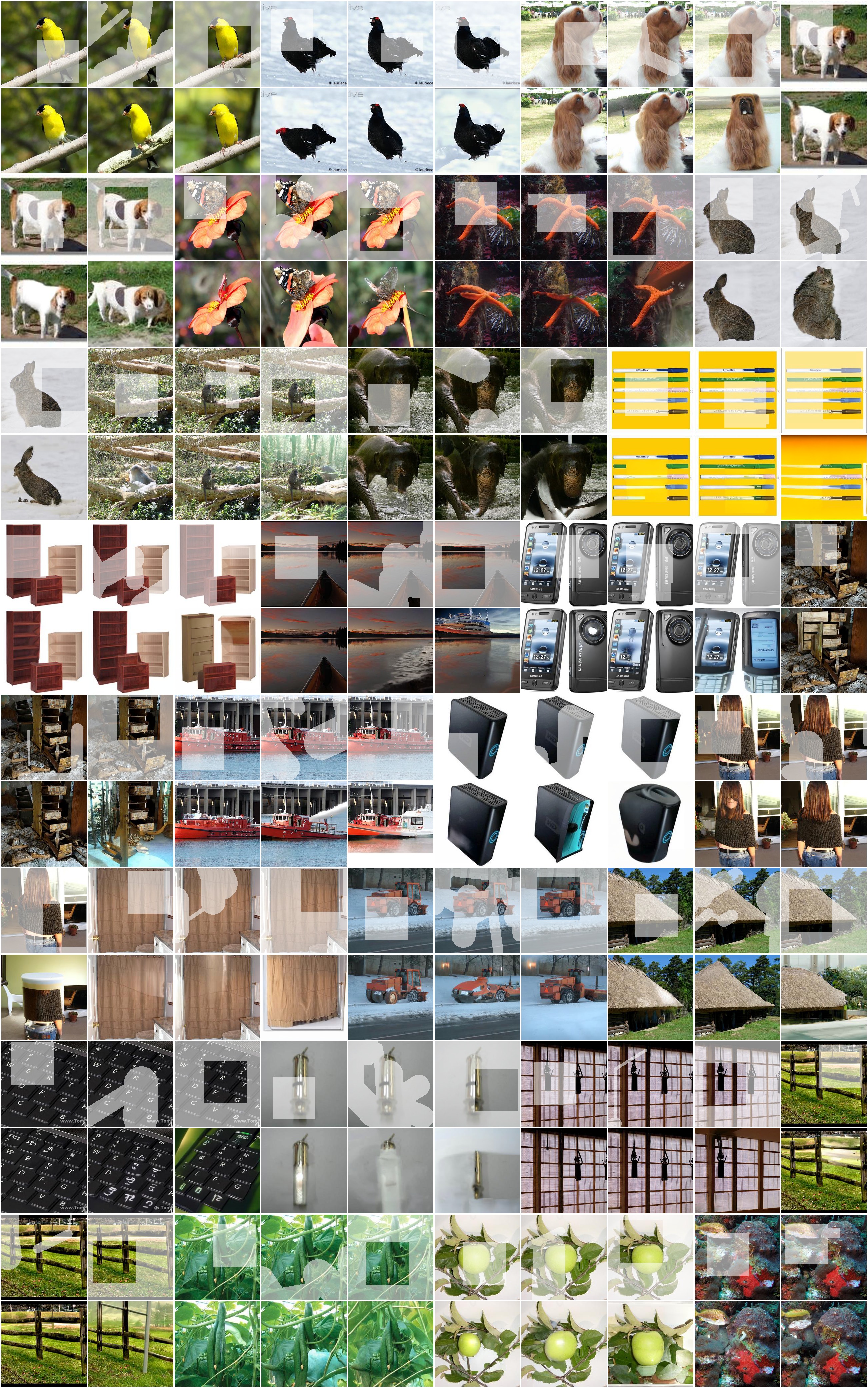}
	\caption{
     ImageNet inpaint grid with NFE=100. 
	}
\label{fig:in_inpaint_grid}
\end{figure}

\begin{figure}[h]
	\centering
	\includegraphics[width=0.95\linewidth]{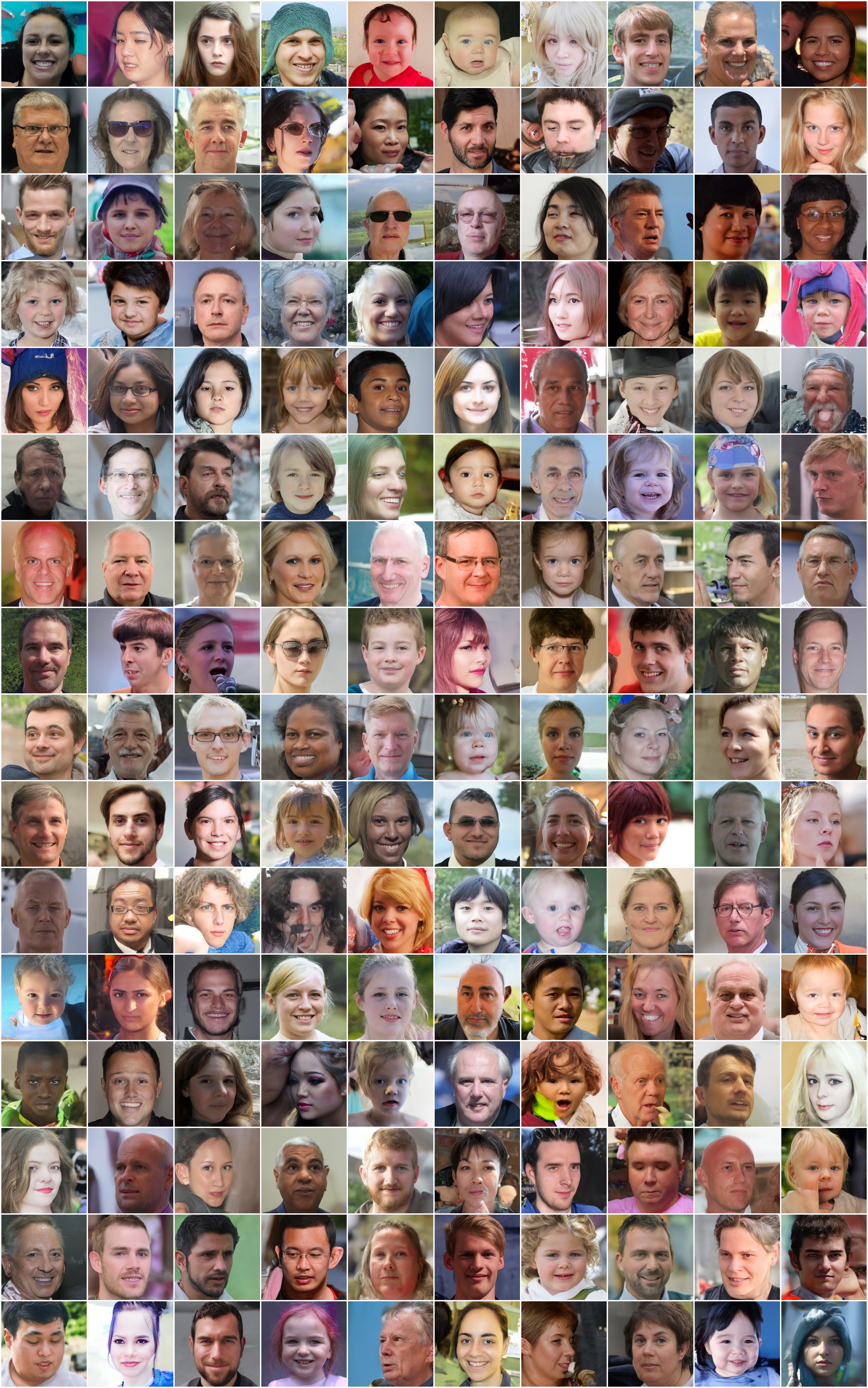}
	\caption{
     FFHQ unconditional generation grid with NFE=128. Our FID: 15.55 and baseline (ADM) FID: 13.93 (NFE=128, DDPM). 
	}
\label{fig:ffhq_gen_grid}
\end{figure}

\begin{figure}[h]
	\centering
	\includegraphics[width=0.95\linewidth]{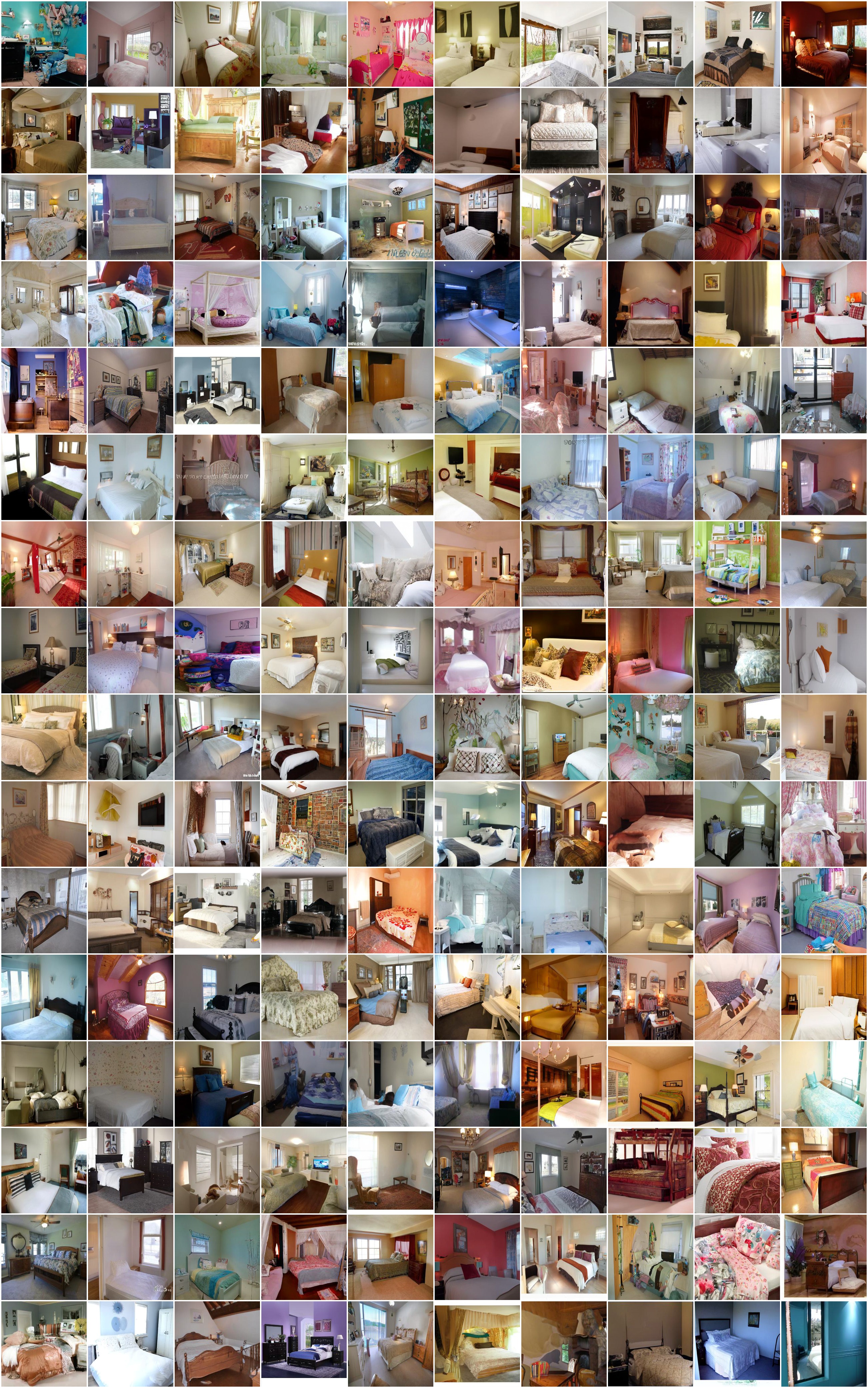}
	\caption{
     LSUN Bedroom unconditional generation grid with NFE=128. Our FID: 3.04 and baseline (ADM) FID: 5.71  (NFE=128, DDPM). 
	}
\label{fig:lsun_gen_grid}
\end{figure}

\begin{figure}[h]
	\centering
	\includegraphics[width=0.95\linewidth]{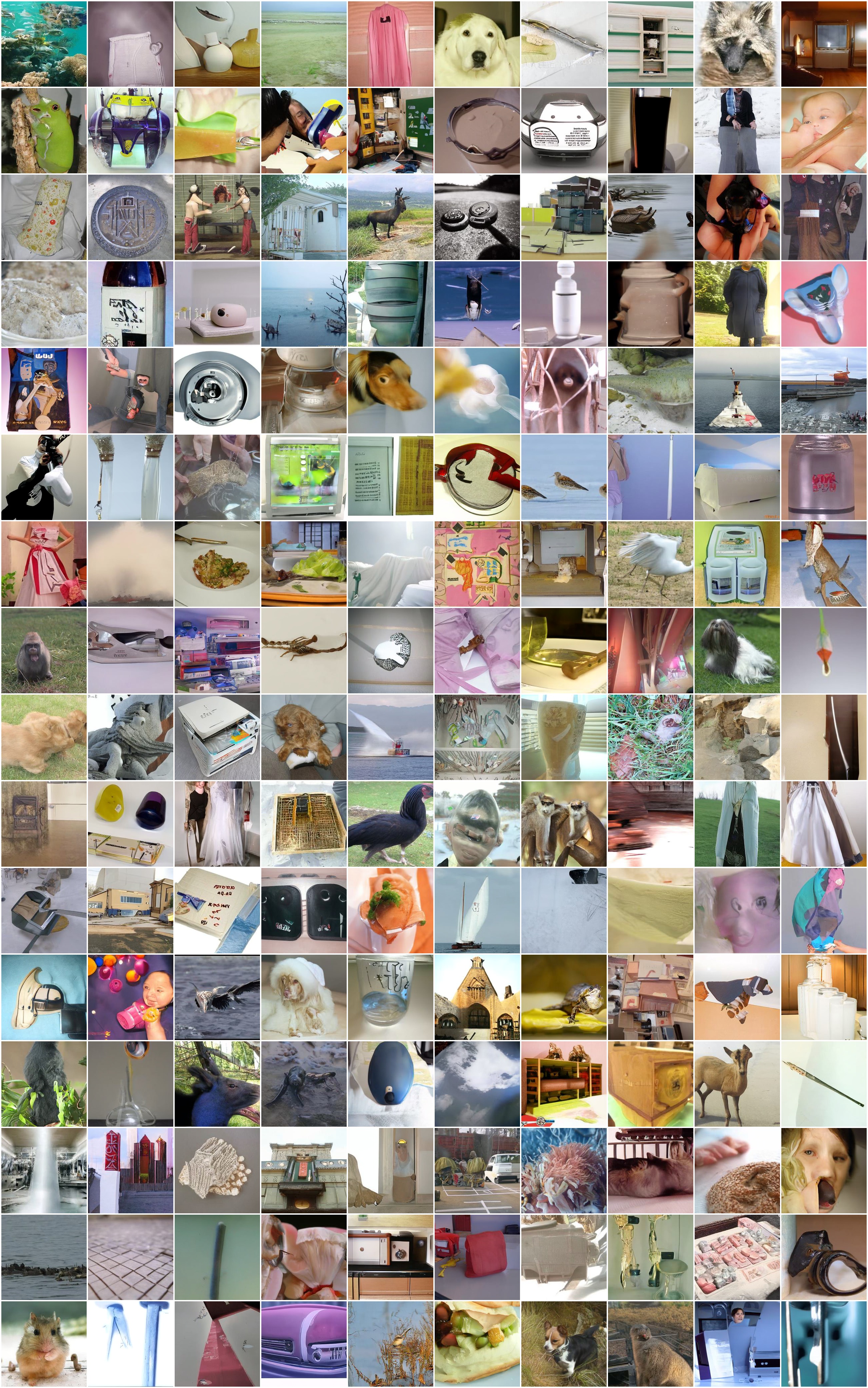}
	\caption{
     ImageNet unconditional generation grid with NFE=128. Our FID: 33.17 and baseline (ADM) FID: 26.42  (NFE=128, DDPM). 
	}
\label{fig:in_gen_grid}
\end{figure}

Figure~\ref{fig:comp} shows the qualitative results compared to DDNM and DPS with VPD. As DDNM and DPS are training-free methods, we use our finetuned ADM model with 100 NFE. 
Figures~\ref{fig:ffhq_inpaint_grid}-\ref{fig:in_inpaint_grid} give further inpainting results on FFHQ, LSUN Bedroom, and ImageNet, and 
Figures~\ref{fig:ffhq_gen_grid}-\ref{fig:in_gen_grid} unconditional samples from the same models. 
Unconditional generation is the case $\gamma=1$, which the training mixture of $\S$~\ref{sec:inpaint_train} samples with probability $p_{\text{uni}}$.
Figure~\ref{fig:gradual_changes} sweeps $\gamma$ on ImageNet with a class condition. At large $\gamma$ the object inside the mask is replaced and the background is untouched; as $\gamma$ decreases the background is progressively regenerated as well, until at $\gamma=1$ the image is fully regenerated from the class condition alone.

\begin{table}[t]
    \centering
    \caption{Quantitative results of motion in-betweening under the CondMDI evaluation protocol on HumanML3D with N=4640 samples, all methods are re-evaluated. $\dagger$ represents that model receives four consecutive frames of keyframe.}
    \resizebox{\columnwidth}{!}{
    \begin{tabular}{c|c|c|cccccc}
    \Xhline{1pt}
         Method & Conditioning & NFE & FID$\downarrow$ & R-precision (Top-3)$\uparrow$ & Diversity $\rightarrow$ & Foot Skate Ratio $\downarrow$ & kf-err (root) $\downarrow$ & kf-err (all) \\
         \hline
         Ground Truth & -- & -- & -- & 0.771 & 9.36 & 0.072 & -- & -- \\
         \hline
         MDM + imputation & $K=1$ & 1000 &  0.809 & 0.680  &8.81  & 0.089  &0.827  & 0.838    \\
         MDM + imputation $\dagger$ & $K=1$ & 1000 &0.865  &0.700  &8.47      &0.087& 0.800 &0.808     \\
          
         OmniControl (root-joint condition) & $K=1$ & 1000 &  0.906 & 0.724 & {9.05} & {0.064} & {0.011} & {0.168}  \\
         OmniControl (root-joint condition) $\dagger$ & $K=1$ &  1000& 1.191     & 0.721  & 8.86  &{0.067} & {0.016} &0.166    \\
         
         CondMDI & $K=1$ & 1000 &  {0.150} & {0.752} & {9.68} & 0.099 & 0.267 & 0.269    \\ 
         CondMDI$\dagger$ & $K=1$ & 1000 &{0.231} &{0.741} & 9.66      &0.089 &0.159 & {0.161}       \\ 
         
         VPD (ours)$\dagger$ & $K=1$ & 64 & {0.106} & {0.773} & {9.37}      & {0.080}   &{0.042} & {0.057}    \\ 
         
         \hline
         
         MDM + imputation & $K=5$ & 1000 & 3.971 & 0.659 & 8.18 & 0.132 & 0.746 & 0.756   \\
         MDM + imputation$\dagger$ & $K=5$ & 1000 & 1.733 & 0.730 & 8.26      &0.102 & 0.621  &0.627     \\
                  
         OmniControl (root-joint condition) & $K=5$ & 1000 & 1.446 &0.736 &9.05 &{0.067}  &{0.048} & 0.174    \\
         OmniControl (root-joint condition)$\dagger$ & $K=5$ & 1000 & 1.402     &0.747  &9.23   &{0.070} & {0.051} & 0.165    \\
      
         CondMDI & $K=5$ & 1000 & {0.030} & {0.766}      &{9.26} &{0.095}  & 0.112 & {0.113}     \\
          CondMDI$\dagger$ & $K=5$ & 1000 &  {0.083} & {0.752} & 9.56      &0.091  & 0.070 &{0.072}      \\ 
          
         VPD (ours)$\dagger$ & $K=5$ & 64 & {0.038} & {0.779}   & {9.51}      &{0.085}  &{0.022} & {0.032}   \\ 
         \hline
         
         MDM + imputation & $K=20$ & 1000 & 5.321& 0.686  & 8.24   & 0.228  & 0.519 &0.526    \\ 
          MDM + imputation$\dagger$ & $K=20$ & 1000 & 0.479  & {0.773} &8.93   &0.091 & 0.255 &0.260     \\ 
         
         OmniControl (root-joint condition) & $K=20$ & 1000 & 2.159 & 0.730  &8.97  & {0.070}  &0.059 & 0.160    \\
          OmniControl (root-joint condition)$\dagger$ & $K=20$ & 1000 & 0.933     & 0.758 &8.89  & {0.072} & 0.059 & 0.152     \\ 
         
         CondMDI & $K=20$ & 1000 & {0.017}& {0.767}  &{9.47} & 0.090& 0.053  &0.054   \\ 
          CondMDI$\dagger$ & $K=20$ & 1000 & {0.022} & {0.765} & 8.80      & 0.090 &{0.035} &{0.036}    \\ 
         
         VPD (ours)$\dagger$ & $K=20$ & 64 & {0.037} &{0.773}  & {9.24}    &{0.082} &{0.011} & {0.017}     \\ 
    \Xhline{1pt}
    \end{tabular}
    }
    \label{tab:in_between_v2}
\end{table}

\begin{table}[t]
    \centering
\caption{{Few-step sweep on FFHQ box masks (FID / LPIPS). DDNM and DPS use the same model as VPD TVR with a different sampler. AsyncPatch is our reimplementation, trained with its level distribution on the same model.}}
\resizebox{\columnwidth}{!}{
\begin{tabular}{l cccccc}
\Xhline{1pt}
NFE & VPD TVR (w/ Thm C.2) & AsyncPatch$^\dagger$ (w/ Thm C.2) & VPD TVR (w/o Thm C.2) & AsyncPatch$^\dagger$ (w/o Thm C.2) &  DDNM & DPS \\ 
\hline
4 & \textbf{25.98} / 0.1201 & 153.83 / 0.3134 & 27.77 / \textbf{0.1042} & 131.42 / 0.2278 &  47.56 / 0.1650 & 69.11 / 0.1998  \\
8 & \textbf{23.11 / 0.0732} & 23.78 / 0.0752 &  25.26 / 0.0806 & 26.07 / 0.0834 & 27.72 / 0.1127 & 58.60 / 0.1669 \\
16 & \textbf{22.28 / 0.0673} & 23.11 / 0.0713 & 23.22 / 0.0708 & 24.35 / 0.0754 &  23.77 / 0.0926 & 50.71 / 0.1536 \\
32 & \textbf{21.86 / 0.0650} & 22.67 / 0.0689 & 22.24 / 0.0663 & 23.26 / 0.0709 & 23.24 / 0.0814 & 36.53 / 0.1238 \\
64 & \textbf{21.55 / 0.0651} & 22.25 / 0.0683 & 21.62 / 0.0654 & 22.52 / 0.0692 &  23.72 / 0.0757 & 26.78 / 0.0982 \\
\Xhline{1pt}
\end{tabular}
}
\label{tab:few_steps}
\end{table}

\begin{table}[t]
    \centering
\caption{{Stochastic ($\kappa$=5) versus near-deterministic ($\kappa$=5000) training on FFHQ (FID / LPIPS). $\Delta$ is deterministic minus TVR.}}
\begin{tabular}{l ccccc}
\Xhline{1pt}
NFE & mask & VPD TVR ($\alpha_T=5$) & deterministic ($\alpha_T=5000$) & $\Delta$ FID & $\Delta$LPIPS \\ 
\hline
4   & box     & 25.98 / 0.1201     & 27.26 / 0.1219  & +1.28 & +0.0018 \\
4 & wide & 38.19 / 0.1825 & 40.61 / 0.1850 & +2.42 & +0.0025 \\
4   & extreme & 96.28 / 0.4467 & 102.77 / 0.4414  & +6.49 & $-$0.0053 \\
\hline
8   &box & 23.11 / 0.0732 & 23.38 / 0.0737 & +0.27 &+0.0005 \\
8   & wide& 24.14 / 0.1179& 24.38 / 0.1190 & +0.24 & +0.0012 \\
8  & extreme & 51.92 / 0.3254 &52.47 / 0.3240  &+0.55 & $-$0.0013 \\
\hline
16  & box   &22.28 / 0.0673  & 22.38 / 0.0677 & +0.11 & +0.0003 \\
16 & wide    & 22.77 / 0.1090 & 23.08 / 0.1104  &+0.31 & +0.0014 \\
16  &extreme & 38.96 / 0.3023  &40.30 / 0.3049  & +1.34&+0.0026 \\
\hline
32  &box    & 21.86 / 0.0650     & 21.88 / 0.0654 &+0.02 & +0.0005 \\
32  & wide & 21.99 / 0.1051   &22.19 / 0.1059  & +0.20 & +0.0009 \\
32  & extreme & 31.18 / 0.2926   & 32.09 / 0.2949  & +0.91& +0.0023 \\
\hline
64  &box &21.55 / 0.0651     & 21.56 / 0.0649&+0.00 & $-$0.0002 \\
64  &wide   &21.98 / 0.1053     & 22.05 / 0.1060  &+0.06 & +0.0007 \\
64  & extreme &26.96 / 0.2924     & 27.53 / 0.2930 & +0.57 & +0.0005 \\
\Xhline{1pt}
\end{tabular}
\label{tab:det}
\end{table}

\begin{figure}[ht]
	\centering
	\includegraphics[width=1\linewidth]{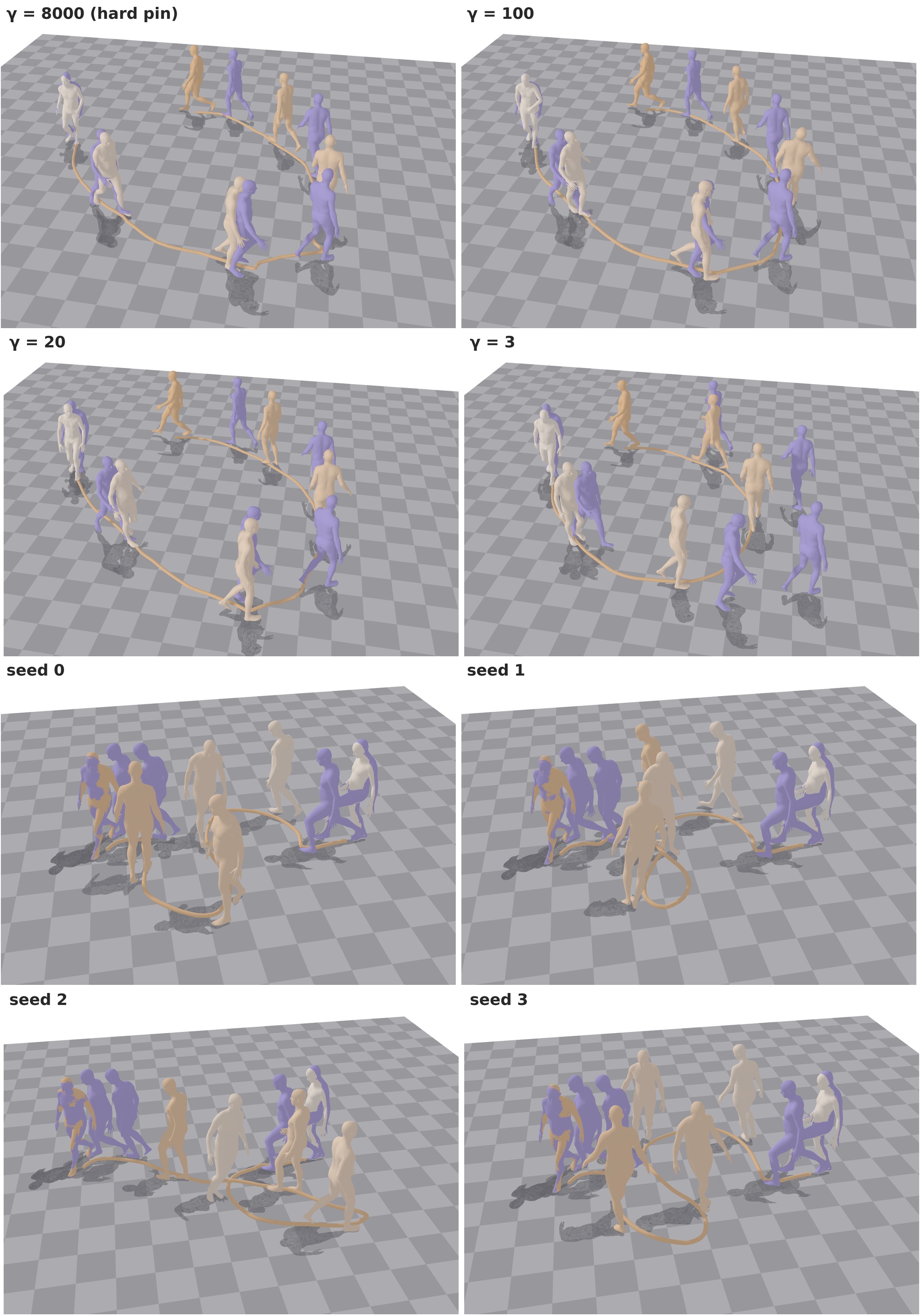}
	\caption{
    \textbf{Top:} the effect of different $\gamma$. Generated motion doesn't fulfill the keyframes when $\gamma=3$. \textbf{Bottom:} diverse generation with different seed. 
	}
\label{fig:motion_diversity}
\end{figure}

\begin{figure}[h]
	\centering
	\includegraphics[width=1\linewidth]{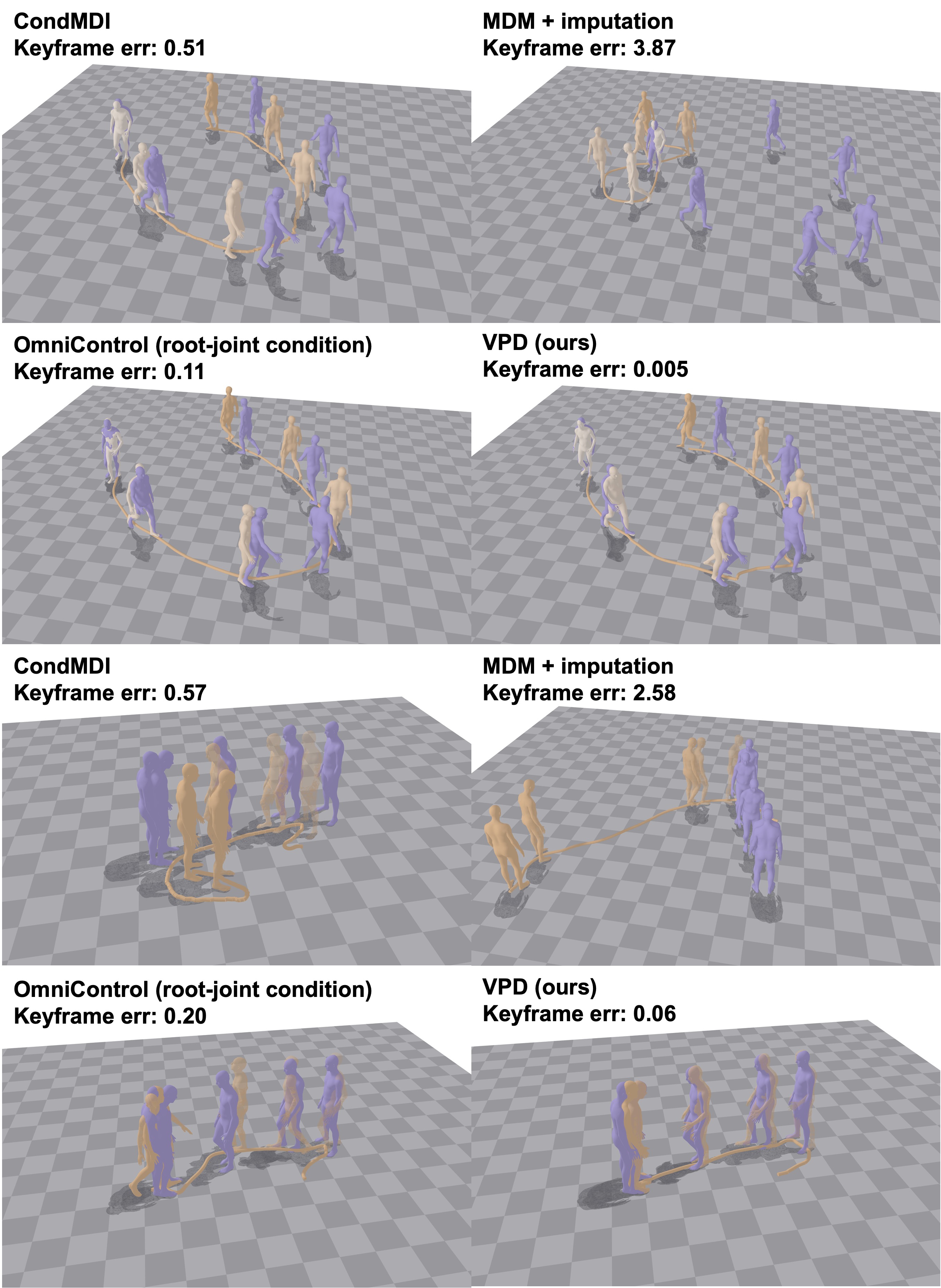}
	\caption{
     Qualitative in-betweening comparison. Purple: given keyframe poses (ground truth); orange: generated poses at the same frames, with the generated root trajectory on the floor. All methods receive identical keyframes; OmniControl is conditioned on their root positions only. \textbf{Top}: prompt "a person walking by making a large circle", one keyframe every 20 frames (10 keyframes). \textbf{Bottom}: prompt "a person walks in a counter clockwise circle and turns around…" with K=5 random keyframes.
	}
\label{fig:motion_comp1}
\end{figure}

\end{document}